\pdfoutput=1
\documentclass[10pt]{article}
\usepackage[preprint]{tmlr}
\usepackage[utf8]{inputenc}
\usepackage[T1]{fontenc}
\usepackage{amsmath, amssymb, amsthm, mathtools}
\usepackage{booktabs, multirow, graphicx, xcolor, microtype}
\usepackage{hyperref, url}

\usepackage{amsmath,amsfonts,bm}

\def\eqref#1{equation~\ref{#1}}

\def\1{\bm{1}}

\DeclareMathAlphabet{\mathsfit}{\encodingdefault}{\sfdefault}{m}{sl}
\SetMathAlphabet{\mathsfit}{bold}{\encodingdefault}{\sfdefault}{bx}{n}

\newcommand{\E}{\mathbb{E}}

\newcommand{\ms}[2]{#1{\scriptsize$\,\pm\,$#2}}

\newcommand{\Qhat}{\hat Q}
\newcommand{\tstar}{\tau^\star}

\newtheorem{lemma}{Lemma}

\newtheorem{corollary}[lemma]{Corollary}
\theoremstyle{definition}
\newtheorem{definition}[lemma]{Definition}
\newtheorem{remark}[lemma]{Remark}

\title{Preference Alignment for Probabilistic Forecasts:\\The Decision Rule Matters More Than the Objective}

\author{\name Jo\~{a}o Sousa \email d20210022@novaims.unl.pt \\
        \addr NOVA Information Management School (NOVA IMS), Universidade Nova de Lisboa, Portugal
        \AND
        \name Roberto Henriques \email roberto@novaims.unl.pt \\
        \addr NOVA Information Management School (NOVA IMS), Universidade Nova de Lisboa, Portugal}

\begin{document}
\maketitle

\begin{abstract}
Preference alignment and decision-focused training are increasingly used to make probabilistic
forecasts serve downstream decisions. We ask when this can help, and whether the alignment objective
matters. In a controlled study on five public benchmarks, with every choice made on validation and a
shared training budget, the answer depends on how the forecast is consumed. A consumer that reads the
forecast at the cost-optimal quantile is served best by a calibrated quantile regressor. A consumer
that always reads the median pays up to 51\% of its cost, a price we show is a Bregman divergence of
the quantile function and can be computed before deployment. Three simple producer-side fixes recover
essentially all of it: training the consumed label at the critical ratio, a one-parameter blend, or
adaptive conformal recalibration, the only one that is robust to drift. A DPO-style fine-tune behaves
as direct cost minimization with a brake and changes cost by at most about 5\%, while whether its
training target matches the label the consumer reads changes it by up to 70\%. The findings hold in a
multi-period base-stock simulation, with a 28$\times$ larger transformer and with an LSTM.
\end{abstract}

\section{Introduction}
\label{sec:intro}

Should a probabilistic forecaster be fine-tuned with a preference objective when its forecasts feed a
decision? Preference alignment, the DPO- and RLHF-style training behind instruction-tuned language
models, has recently been applied to forecasters~\citep{sousa2026temporal,qi2025timehf}, alongside
decision-focused learning~\citep{donti2017task,elmachtoub2022smart,mandi2024decision}. Both move a
forecast away from calibration in the hope of cheaper decisions. We find that whether this helps is
decided by how the forecast is consumed, not by the training objective, and that where it helps,
classical tools already capture the gain.

Forecasts are rarely the end product. An inventory system orders against them, a grid operator
sizes reserves from them, and the cost of an error depends on its direction: running out typically
costs several times more than holding an extra unit.

Two questions are usually left implicit. First, \emph{when} can distorting a probabilistic forecast
improve a decision at all? Second, when it can, does the \emph{alignment objective} matter, or would
minimizing the decision cost directly do as well? Both questions bear on any method that trains a
forecaster on a decision cost, whether through the optimization layer, by reweighting a quantile loss
or with a preference objective. We answer them for the newsvendor decision, which underlies safety
stock, reserve sizing and most of the motivating examples in this literature, under a protocol
designed so that the answer cannot be an artifact of tuning on the test set or of an undertrained
baseline. As the instance of preference alignment we take a DPO-style fine-tune on a tail-weighted
multi-quantile cost, and we compare it with the identical fine-tune under direct cost minimization,
so that only the objective differs. For practitioners, the results give a test of whether a deployed
forecast needs decision-specific training at all; for method designers, they separate the training
target from the objective. The study is an account of an existing technique, preference alignment, applied to a new
class of models, and of where it does and does not help.

\paragraph{Findings.}
\begin{enumerate}
\item \textbf{The consumer decides whether alignment can help.} If the consumer queries the forecast
at the critical ratio $\tstar$ (an \emph{adaptive} consumer), a forecast calibrated for the test
distribution is optimal. Empirically, on the four datasets without strong holdout drift no method we test
beats calibrated quantile regression for this consumer (Section~\ref{sec:adaptive}). This is
classical, and the decision-calibration literature already covers it (Section~\ref{sec:related});
we confirm it on real forecasters. Under drift the forecast is no longer calibrated for the test
period, and the guarantee lapses (ETTh1).
\item \textbf{A fixed readout has a price, and it can be computed in advance.} A consumer that always
orders one label (here the median) pays $(c_u+c_o)\int_{1/2}^{\tstar}(Q(u)-Q(\tfrac12))\,du$
relative to the adaptive consumer. The regret identity behind this follows from known results on
quantile scoring functions (Lemma~\ref{lem:regret}); our use of it is as a pre-deployment screen. On
validation it predicts the realized price within 12--28\% on the three datasets without strong
drift in either period, and fails, as it must, under drift (Section~\ref{sec:price}). The price, and its recovery by
adaptive recalibration, also appear for a frozen pretrained foundation model and, under backlogging,
in a multi-period base-stock policy with lead times; under lost sales the critical-ratio quantile is
itself the wrong order level at longer lead times, and only the consumer can fix that
(Appendix~\ref{app:basestock}).
\item \textbf{Moving the adaptation to the producer recovers the price.} A fixed consumer cannot
change what it reads, but the producer can change what it publishes under that label. Training the
consumed label at $\tstar$ (the deep-newsvendor recipe of
\citet{ban2019big,oroojlooyjadid2020applying}), a one-parameter blend tuned on validation, and
adaptive conformal inference (ACI)~\citep{gibbs2021adaptive} applied by the producer each match the
adaptive consumer's cost on the datasets without strong drift. All three require the producer
to know the cost ratio; ACI also needs outcome feedback. A cost-aware fine-tune does the same
(96--102\% of the price) once its cost is the consumed label's newsvendor cost; with the
tail-weighted multi-quantile cost, which gives the median at most 1.2\% of its
weight, it recovers 5--46\% at our benchmarks' cost ratios and between $-6\%$ and 92\% across a sweep of
other ratios (Section~\ref{sec:fixed}).
\item \textbf{Under drift, only adaptive recalibration is robust.} On ETTh1, whose holdout drifts
downward, everything that moves the median all the way to $\tstar$ over-orders: $\tstar$-pinball and the
median-targeted fine-tune are the two worst methods. The multi-quantile fine-tune scores best (0.294),
but only because it stops short of its target; ACI ties it (3/5 seeds, bootstrap interval spanning
zero) without training and without relying on that accident. On ETTh2, whose validation period drifts,
the blend recovers 46\% of the price and ACI all of it.
\item \textbf{The preference objective is direct minimization with a brake.} Under identical
initialization, batches and budget, the DPO form down-weights samples on which the model already beats
its frozen reference. When the fine-tune stops short of its target, this costs: with each form tuned on
validation, direct cost is lower in 5/5 seeds on Energy and Electricity, and raising the temperature
from $\beta=0.5$ to 5 strengthens the brake and the loss (the loss only for this model, not a larger one or an LSTM;
Appendix~\ref{app:xl}). When the target overshoots, it helps: on ETTh1,
the median-targeted DPO form beats its direct form in 5/5 seeds; on ETTh2 the composite DPO form is
2\% lower, because part of the move it damps does not transfer to the holdout. At twice the learning rate the
difference disappears. In every comparison the objective moves cost by at most about 5\%, against up
to 70\% for the choice of target (Section~\ref{sec:objective}).
\item \textbf{Alignment changes what labels mean.} An aligned median covers 54--99\% of outcomes; a
consumer that trusts labels must be given the label-to-coverage map (Section~\ref{sec:labels}).
\end{enumerate}

These are mostly negative results, and they correct an earlier version of this work, whose gains
came from selecting a configuration on the evaluation split and from an undertrained quantile
regressor. Under the protocol here every remaining gain is matched or exceeded by a baseline that
needs no preference machinery.

\section{Related work}
\label{sec:related}

\paragraph{Calibration for downstream decisions.}
A line of work asks which property of a forecast guarantees good decisions for agents that
\emph{best-respond} to it. For multi-class prediction, \citet{zhao2021calibrating} show that
distribution calibration is equivalent to decision calibration for all losses, and that restricting
to losses with $K$ actions gives a notion whose sample complexity is polynomial in $K$ and the number
of classes rather than growing with the predictor's support. For regression,
\citet{sahoo2021reliable} show that average calibration does not guarantee that the loss of threshold
decisions on the forecast CDF is estimated correctly, and propose threshold calibration as the
condition that does. Omnipredictors~\citep{gopalan2022omnipredictors} are multicalibrated predictors that, after a
loss-specific post-processing, compete with the best hypothesis in a class for a family of losses. In
sequential binary prediction, U-calibration~\citep{kleinberg2023ucalibration} is necessary and
sufficient for every agent with an unknown bounded scoring rule to have sublinear regret, and
\citet{qiao2025truthfulness} give a decision-theoretic calibration measure that is also truthful.
\citet{roth2024forecasting} guarantee diminishing swap regret to all best-responding agents with
utilities affine in a $d$-dimensional state, using forecasts that are not calibrated but unbiased on
events derived from best-response regions.
\emph{Relation to this work.} These guarantees concern consumers who apply a loss-specific Bayes,
best-response or post-processing rule to the forecast: our adaptive consumer. Our result for that
regime follows from this literature, and we state it only for completeness. What lies outside it is
the \emph{fixed-readout} consumer, whose rule is the same label for every cost ratio. Decision
calibration in its general form~\citep[Def.~2]{zhao2021calibrating} does cover arbitrary decision
rules, but what it guarantees for such a rule is that its loss is \emph{estimated} correctly, not
that the loss is low: a perfectly calibrated forecast read at the median incurs exactly the cost it
predicts, which is not the minimum. For a fixed-readout consumer the cost-minimizing report is
miscalibrated at the consumed label, so the question becomes which label must carry which coverage.
Lemma~\ref{lem:regret} prices exactly that.

\paragraph{Learning newsvendor decisions directly.}
When the cost ratio is known, the newsvendor order can be learned from features by quantile
regression at the critical ratio~\citep{ban2019big} or with a deep network trained on the newsvendor
cost~\citep{oroojlooyjadid2020applying}. Our $\tstar$-pinball baseline is this approach applied to a
fixed label. It is the strongest trained fixed-readout method on four of five benchmarks, and we recommend
it, not a preference objective, as the default.

\paragraph{Decision-focused learning.}
Decision-focused and predict-then-optimize methods train a predictor through the downstream
optimization problem~\citep{donti2017task,elmachtoub2022smart,mandi2024decision}; \citet{donti2017task}
already include an inventory task. For newsvendor decisions the decision loss is itself a scaled
pinball loss, so the framework reduces to cost-weighted quantile regression. Our matched comparison
(Section~\ref{sec:objective}) shows that a DPO-style comparison against a frozen reference is not a better
route than minimizing that loss directly.

\paragraph{Scoring functions for quantiles.}
Quantiles are optimal point forecasts exactly under generalized piecewise-linear
losses~\citep{gneiting2011quantiles}, and consistent scoring functions for quantiles are mixtures of
elementary scores with decision-theoretic interpretations, which support forecast rankings via
Murphy diagrams~\citep{ehm2016quantiles}. Lemma~\ref{lem:regret} writes the regret of the elementary
(newsvendor) score as a Bregman divergence on the probability scale. It follows from this machinery
together with the identity $\E(Y-a)_+=\int_0^1(Q(u)-a)_+\,du$ familiar from CVaR
optimization~\citep{rockafellar2000optimization}. We claim no novelty for the identity, only for its
use as a pre-deployment price of a fixed readout and as an account of what label coverage is worth.

\paragraph{Recalibration under distribution shift.}
Adaptive conformal inference~\citep{gibbs2021adaptive} maintains long-run coverage without
exchangeability by updating the target level online. Used as a fixed-readout rule (query the
calibrated forecast at an adaptively updated level), it matches or beats every learned method on our
benchmarks.

\paragraph{Aligning evaluation with downstream value.}
\citet{shahroudi2025aligning} learn a weighted (threshold-weighted CRPS) scoring rule whose scores
track the downstream cost of decisions, with a newsvendor inventory problem among their experiments.
They align the evaluation, keep the consumer Bayes-optimal under the forecast, and leave training to
future work. Our work is complementary: we keep the evaluation fixed (the realized newsvendor cost)
and ask what the forecast must look like when the consumer is \emph{not} Bayes-optimal.
\citet{wang2026multiobjective} choose linear-pool weights for count-demand forecasts by multi-objective
optimization of a proper score and inventory metrics, with orders at the critical-ratio quantile of
the pooled forecast. Their consumer is therefore adaptive, yet the score-optimal and cost-optimal
weights differ. This is consistent with our analysis: the adaptive guarantee requires the forecast
family to reach the true conditional distribution, which a pool of a few fixed models generally
cannot. Cost-aware selection can then help even an adaptive consumer; with flexible neural
forecasters we find no such gap (Section~\ref{sec:adaptive}).

\paragraph{Preference and RL fine-tuning of forecasters.}
TimeHF~\citep{qi2025timehf} fine-tunes a large time-series model with an RLHF objective it calls
Timeseries Policy Optimization\footnote{Not to be confused with the temporal preference optimization
of \citet{sousa2026temporal}; the two share an acronym but not a method.}: point forecasts are wrapped
in unit-variance Gaussians to obtain policy probabilities, forecasts from expert-built models are
the preferred outputs, and the supervised model's forecast is the baseline. It reports
accuracy gains (MSE, MAE, forecast accuracy) over PPO, DPO and RLOO variants. Temporal preference
optimization~\citep{sousa2026temporal} aligns point forecasters to asymmetric costs with DPO and is
the setting we started from. Neither evaluates probabilistic forecasts under a downstream decision,
and neither compares the preference objective with a control that minimizes the same target directly
under a matched budget. That control is the test we add.

\section{Setting: two consumers and the price of a fixed readout}
\label{sec:setting}

A forecaster reports, for each forecast origin and horizon step, a quantile function $\Qhat$ on a
grid of levels $\{0.05,0.10,0.25,0.50,0.75,0.90,0.95\}$, linearly interpolated between them. The
outcome $Y$ has true conditional quantile function $Q$. A consumer places an order $a$ and pays the
newsvendor cost
\begin{equation}
c(a,y)=c_u\,(y-a)_+ + c_o\,(a-y)_+,\qquad \tstar=\frac{c_u}{c_u+c_o}.
\label{eq:newsvendor}
\end{equation}
We set $c_o=1$ and $c_u=\alpha$, so $\tstar=\alpha/(\alpha+1)$.

\begin{definition}[Consumers]
\label{def:consumers}
An \emph{adaptive} consumer orders $a=\Qhat(\tstar)$. For the newsvendor cost this is the same as
minimizing expected cost under the reported distribution. A \emph{fixed-readout} consumer orders
$a=\Qhat(\tau_0)$ for a level $\tau_0$ it cannot change; we study the median, $\tau_0=\tfrac12$,
the most common case (a downstream system that consumes ``the forecast'').
\end{definition}

\begin{definition}[Coverage]
\label{def:calibration}
The \emph{coverage} of an order $a$ is $r=\Pr(Y\le a)$. A forecaster is calibrated at level $\tau$ if
$\Pr(Y\le\Qhat(\tau))=\tau$. The calibration error we report is the mean absolute deviation between
empirical and nominal coverage over the seven levels.
\end{definition}

\begin{lemma}[Regret is a Bregman divergence in coverage; cf.~\citealp{gneiting2011quantiles,ehm2016quantiles}]
\label{lem:regret}
Let $Q$ be continuous and strictly increasing, with $\E|Y|<\infty$, and let $G(\tau)=\int_0^\tau Q(u)\,du$.
For an order with coverage $r$, i.e.\ $a=Q(r)$,
\begin{equation}
\E\,c(Q(r),Y)-\E\,c(Q(\tstar),Y)=(c_u+c_o)\,D(\tstar,r),\qquad
D(\tstar,r)=\int_r^{\tstar}\big(Q(u)-Q(r)\big)\,du .
\label{eq:regret}
\end{equation}
$D(\tstar,r)=G(\tstar)-G(r)-G'(r)(\tstar-r)$ is the Bregman divergence of the convex function $G$, so it is
nonnegative and vanishes only at $r=\tstar$.
\end{lemma}
The proof is three lines (Appendix~\ref{app:proofs}) and is verified numerically for normal, Laplace,
Student-$t$, lognormal and gamma outcomes, with coverage on both sides of $\tstar$. Three consequences
organize the experiments.

\begin{corollary}[Adaptive consumers need calibration, and nothing else]
\label{cor:adaptive}
If $\Qhat=Q$, the adaptive consumer's order has coverage $\tstar$ and zero regret. No report does
better.
\end{corollary}

\begin{corollary}[A fixed readout needs that label at $\tstar$]
\label{cor:fixed}
A fixed-readout consumer's regret is $(c_u+c_o)D(\tstar,r_0)$, where $r_0$ is the \emph{true} coverage
of the consumed label. It is zero exactly when that label covers $\tstar$, so the cost-minimizing
report is miscalibrated at $\tau_0$ whenever $\tau_0\ne\tstar$.
\end{corollary}

\begin{corollary}[Price of a fixed readout]
\label{cor:price}
For a calibrated forecast read at $\tau_0$, the excess cost over the adaptive consumer is
\begin{equation}
\mathrm{Price}(\tau_0)=(c_u+c_o)\int_{\tau_0}^{\tstar}\big(Q(u)-Q(\tau_0)\big)\,du .
\label{eq:price}
\end{equation}
It depends only on the forecast distribution and the cost ratio, so it can be evaluated on the
calibrated forecast before deployment, to decide whether changing the interface is worth it. For a
Gaussian read at the median, the ratio of fixed to adaptive cost is $\varphi(0)/\varphi(z^\star)$
with $z^\star=\Phi^{-1}(\tstar)$, independent of scale: $1.26\times$, $1.60\times$ and $2.44\times$ at
$\tstar=0.75$, $0.833$ and $0.909$, the critical ratios of our benchmarks.
\end{corollary}

\begin{figure}[t]
\centering
\includegraphics[width=\textwidth]{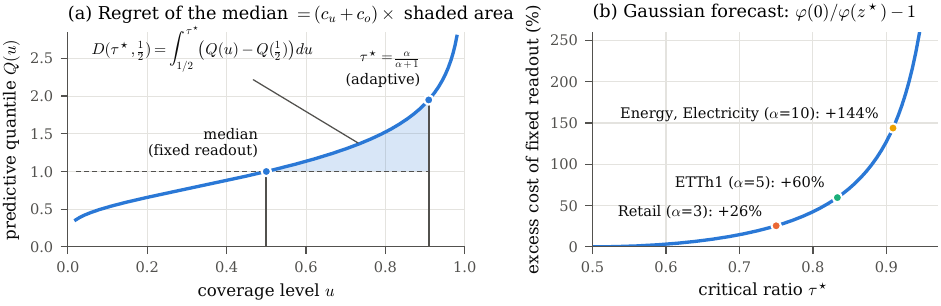}
\caption{The price of a fixed readout. (a) Lemma~\ref{lem:regret} and Corollary~\ref{cor:price}: a
consumer who orders the median of a calibrated forecast, when the cost-optimal order is the
$\tstar$-quantile, pays $(c_u+c_o)$ times the shaded area (lognormal example, $\alpha=10$).
(b) For a Gaussian forecast, the excess cost relative to the adaptive consumer at the critical
ratios of our benchmarks.}
\label{fig:regret}
\end{figure}

\begin{remark}[Coverage errors cost most in the tails]
\label{rem:tails}
If $Q$ is differentiable at $\tstar$ with density $f(Q(\tstar))>0$, then near $\tstar$,
$D(\tstar,r)\approx(\tstar-r)^2/\big(2f(Q(\tstar))\big)$. A coverage
error of $\varepsilon$ at the critical level costs $\varepsilon^2/(2f)$, so the same error is far more
expensive at $\tstar=0.95$ than at $0.6$. Average calibration error weights all levels equally and
is therefore the wrong summary for a decision consumer, in line with~\citet{sahoo2021reliable}.
Heavier tails make $f(Q(\tstar))$ smaller and the penalty larger. Section~\ref{sec:labels} checks this
empirically.
\end{remark}

Corollaries~\ref{cor:adaptive} and~\ref{cor:fixed} are the classical critical-fractile argument and
are not contributions. They define what the experiments test: whether learned methods reach the
prescribed coverage, and whether the route they take (a preference objective or a direct one) matters.

\section{Methods compared}
\label{sec:methods}

All learned methods share one architecture: a small patch transformer (PatchTST-style;
\citealp{nie2023patchtst}) with non-crossing quantile heads, in which quantiles above and below the
median are cumulative Softplus increments~\citep{chernozhukov2010quantile,cannon2018non}
(Appendix~\ref{app:protocol}).
\begin{itemize}
\item \textbf{Pinball}: quantile regression~\citep{koenker1978regression} at the nominal levels. A
second copy trained for twice the budget (\textbf{Pinball 2$\times$}) checks convergence.
\item \textbf{$\tstar$-pinball}: quantile regression with every head trained at its cost-optimal level;
the median head is trained at $\tstar$~\citep{ban2019big,oroojlooyjadid2020applying}. The previous
version of this paper called this the ``utility-optimal oracle''. It is not an oracle: it is a
baseline learned from the same training data.
\item \textbf{Cost-aware fine-tune}: start from the pinball model after 2/3 of the budget, freeze a
copy as reference, and fine-tune on the composite asymmetric quantile cost
$C=\sum_h\gamma^{h-1}\sum_q w(q)\big[\alpha_q^-(y_h-\Qhat_h(q))_+ + \alpha_q^+(\Qhat_h(q)-y_h)_+\big]$, whose
per-head minimizer is the cost-optimal level of $\tstar$-pinball. Two forms:
the \textbf{DPO form} (the Prob-TPO objective of our earlier version),
$-\log\sigma\big(\beta(C_{\mathrm{ref}}-C_\theta)/s\big)$, with $s$ the batch mean of $|C_\theta|+|C_{\mathrm{ref}}|$;
and the \textbf{direct form}, $\tfrac{\beta}{2}C_\theta/\mathrm{sg}(s)$, where $\mathrm{sg}$ stops the gradient. The two
gradients are identical at initialization (policy $=$ reference). Both forms add an auxiliary pinball
term with weight $w_{\mathrm{aux}}$ and a soft calibration penalty with weight $\lambda_{\mathrm{cal}}$.
The grid $w_{\mathrm{aux}}\in\{0,0.1,0.3,0.5\}\times\lambda_{\mathrm{cal}}\in\{0,0.1\}$ is searched on
validation separately for each form and seed.
\item \textbf{Blend}: the producer publishes $(1-\lambda)\,\Qhat_{\mathrm{pin}}(\tfrac12)+\lambda\,\Qhat_{\tstar\text{-pin}}(\tfrac12)$, with
$\lambda\in\{0,0.1,\dots,1.2\}$ chosen on validation.
\item \textbf{ACI}: the \emph{producer} publishes, under the label ``median'', the pinball forecast's
quantile at a level updated online, $\tau_{t+1}=\tau_t+\eta(\tstar-\mathrm{covered}_t)$, starting from
$\tstar$~\citep{gibbs2021adaptive}. An outcome is used only once it is fully observed (a delay of
four windows at stride 6 and horizon 24), and the level is clipped to the grid range $[0.05,0.95]$.
$\eta\in\{0,0.005,0.01,0.02,0.05,0.1\}$ is chosen on validation. With $\eta=0$, ACI publishes the
calibrated $\tstar$ quantile as the median, i.e.\ exactly what the adaptive consumer would order.
\item \textbf{Median-targeted fine-tune}: the cost-aware fine-tune of the previous item, in both
forms, with the composite cost replaced by the newsvendor cost of the median head alone (the fixed
consumer's cost), $w_{\mathrm{aux}}=\lambda_{\mathrm{cal}}=0$. Added in response to the observation that the
composite cost gives the median at most 1.2\% of its weight (Section~\ref{sec:fixed}).
\item \textbf{Point-TPO}~\citep{sousa2026temporal}: DPO alignment of the median only, with its own
training recipe (1200 optimizer steps rather than 1800), reported for continuity with the earlier
version.
\end{itemize}

\section{Protocol}
\label{sec:protocol}

The protocol is designed to remove the two flaws of the earlier version: selecting on the test set,
and unequal budgets.
\begin{itemize}
\item \textbf{Chronological three-way split.} Each series is split 80/20 in time into a training
region and a holdout. The last 20\% of the training region is the validation split. Normalization
statistics are computed on the remaining fitting region only.
\item \textbf{Selection on validation only.} Every hyperparameter, grid cell, blend weight and ACI
step size is chosen on validation. The holdout is evaluated once, after all choices are fixed.
\item \textbf{Matched budgets.} Pinball, $\tstar$-pinball and both fine-tune forms use 1800 optimizer
steps (60 batches of 32, 30 epochs). The fine-tunes spend 1200 steps on pinball pretraining and 600
on fine-tuning, from a pretrained state shared by the two forms. Both forms see identical
initialization, batches and grid.
\item \textbf{Windows.} Context 100, horizon 24. Evaluation windows start every 6 steps,
deterministically and in time order: 96/120, 208/272, 461/577, 461/577 and 2000/2560 validation/holdout
windows on Energy, Retail, ETTh1, ETTh2 and Electricity.
\item \textbf{Seeds and comparisons.} Five seeds $\{42,123,456,789,2024\}$. We report mean $\pm$ standard
deviation across seeds and, for key contrasts, the paired difference and the number of seeds in
which it is negative.
\end{itemize}

\paragraph{Datasets and costs.}
UCI household power (hourly, $\alpha=10$), UCI Online Retail II (16 country revenue series,
$\alpha=3$), ETTh1 and ETTh2 (oil temperature of two transformers, $\alpha=5$) and Electricity (40 client load series,
$\alpha=10$)~\citep{hebrail2012individual,chen2012data,zhou2021informer,lai2018modeling}. The cost
ratios are modelling assumptions fixed in advance, giving $\tstar$ of 0.909, 0.750, 0.833, 0.833 and 0.909.
ETTh1's holdout runs below training; ETTh2's validation period runs below both training and holdout.
ETTh2 was added after the first version of this study, as a second dataset with drift.
Costs are reported in normalized units. Appendix~\ref{app:protocol} gives the preprocessing.

\section{Results}
\label{sec:results}

\begin{table}[t]
\centering
\caption{Holdout newsvendor cost of a \textbf{fixed-readout consumer} that orders each method's median
(mean $\pm$ std over 5 seeds; every choice made on validation). Bold: best per column. The reference
row is the adaptive consumer reading the calibrated pinball model at $\tstar$; the gap between the
first and last rows is the realized price of a fixed readout. $^\dagger$Point-TPO uses its own,
smaller training budget.}
\label{tab:fixed}
\small
\resizebox{\textwidth}{!}{\begin{tabular}{@{}lccccc@{}}
\toprule
Fixed readout (orders the median) & Energy ($\tau^\star{=}0.909$) & Retail ($\tau^\star{=}0.750$) & ETTh1 ($\tau^\star{=}0.833$) & ETTh2 ($\tau^\star{=}0.833$) & Electricity ($\tau^\star{=}0.909$) \\
\midrule
Pinball (calibrated) & \ms{2.869}{0.092} & \ms{1.181}{0.017} & \ms{0.321}{0.024} & \ms{0.807}{0.070} & \ms{1.523}{0.066} \\
Pinball, $2\times$ budget & \ms{2.883}{0.048} & \ms{1.169}{0.007} & \ms{0.352}{0.054} & \ms{0.759}{0.015} & \ms{1.433}{0.076} \\
Point-TPO$^\dagger$ & \ms{2.233}{0.016} & \ms{1.137}{0.003} & \ms{0.350}{0.041} & \ms{0.563}{0.023} & \ms{1.023}{0.076} \\
Cost-aware fine-tune, DPO form & \ms{2.370}{0.048} & \ms{1.154}{0.015} & \textbf{\ms{0.294}{0.010}} & \ms{0.773}{0.030} & \ms{1.218}{0.029} \\
Cost-aware fine-tune, direct form & \ms{2.346}{0.050} & \ms{1.145}{0.012} & \textbf{\ms{0.294}{0.009}} & \ms{0.789}{0.044} & \ms{1.212}{0.028} \\
\midrule
$\tau^\star$-pinball & \ms{1.638}{0.021} & \ms{1.106}{0.011} & \ms{0.400}{0.034} & \ms{0.477}{0.012} & \ms{0.759}{0.008} \\
Blend ($\lambda$ on validation) & \textbf{\ms{1.632}{0.024}} & \ms{1.106}{0.011} & \ms{0.304}{0.010} & \ms{0.653}{0.050} & \ms{0.750}{0.013} \\
ACI ($\eta$ on validation) & \ms{1.633}{0.023} & \textbf{\ms{1.095}{0.008}} & \ms{0.297}{0.013} & \textbf{\ms{0.475}{0.005}} & \textbf{\ms{0.744}{0.008}} \\
\midrule
\textit{Reference: pinball queried at $\tau^\star$ (adaptive)} & \textit{\ms{1.633}{0.023}} & \textit{\ms{1.103}{0.008}} & \textit{\ms{0.405}{0.032}} & \textit{\ms{0.475}{0.007}} & \textit{\ms{0.754}{0.010}} \\
\bottomrule
\end{tabular}
}
\end{table}

\subsection{Adaptive consumers: calibrated quantile regression is enough}
\label{sec:adaptive}

Table~\ref{tab:adaptive} reports each method queried at $\tstar$. Calibrated pinball read this way
is the lowest-cost learned model on Energy, Retail and ETTh2, and Pinball~2$\times$ is lowest on Electricity,
where extra training improves calibration. The models that move their quantiles toward decisions do
worse for this consumer, because the shift is applied twice: the composite fine-tunes cost 27--29\% more than
pinball on Energy and 46--53\% more on Electricity when queried at $\tstar$. An earlier version of this
work reported an 18\% advantage on Electricity for this consumer, which vanished under matched budgets. On ETTh1, whose holdout runs
low, every model queried at $\tstar$ over-orders and reading the median is cheaper (Section~\ref{sec:fixed}).

\begin{table}[t]
\centering
\caption{The \textbf{adaptive consumer}: holdout cost when each model is queried at $\tstar$, with CRPS
and the empirical coverage of the model's median (mean $\pm$ std over 5 seeds).}
\label{tab:adaptive}
\small
\resizebox{\textwidth}{!}{\begin{tabular}{@{}lcccccc@{}}
\toprule
 & \multicolumn{3}{c}{Energy} & \multicolumn{3}{c}{Electricity} \\
\cmidrule(lr){2-4}\cmidrule(lr){5-7}
Method & Query $\tau^\star$ & CRPS & Med.\ cov. & Query $\tau^\star$ & CRPS & Med.\ cov. \\
\midrule
Pinball & \ms{1.633}{0.023} & \ms{0.353}{0.004} & 0.54 & \ms{0.754}{0.010} & \ms{0.208}{0.003} & 0.54 \\
Pinball, $2\times$ & \ms{1.683}{0.027} & \ms{0.358}{0.004} & 0.53 & \ms{0.704}{0.006} & \ms{0.194}{0.002} & 0.53 \\
Fine-tune, DPO & \ms{2.078}{0.019} & \ms{0.405}{0.002} & 0.72 & \ms{1.104}{0.021} & \ms{0.257}{0.004} & 0.67 \\
Fine-tune, direct & \ms{2.107}{0.018} & \ms{0.409}{0.002} & 0.72 & \ms{1.153}{0.024} & \ms{0.262}{0.005} & 0.68 \\
$\tau^\star$-pinball & \ms{2.113}{0.031} & \ms{0.580}{0.013} & 0.90 & \ms{1.146}{0.048} & \ms{0.359}{0.011} & 0.92 \\
Point-TPO$^\dagger$ & \ms{1.657}{0.006} & \ms{0.413}{0.004} & 0.70 & \ms{0.972}{0.021} & \ms{0.273}{0.006} & 0.76 \\
\midrule
 & \multicolumn{3}{c}{Retail} & \multicolumn{3}{c}{ETTh1} \\
\cmidrule(lr){2-4}\cmidrule(lr){5-7}
Pinball & \ms{1.103}{0.008} & \ms{0.344}{0.002} & 0.51 & \ms{0.405}{0.032} & \ms{0.131}{0.008} & 0.71 \\
Pinball, $2\times$ & \ms{1.110}{0.005} & \ms{0.343}{0.001} & 0.46 & \ms{0.397}{0.034} & \ms{0.136}{0.009} & 0.69 \\
Fine-tune, DPO & \ms{1.160}{0.078} & \ms{0.358}{0.019} & 0.59 & \ms{0.541}{0.020} & \ms{0.155}{0.006} & 0.83 \\
Fine-tune, direct & \ms{1.195}{0.087} & \ms{0.367}{0.021} & 0.62 & \ms{0.549}{0.025} & \ms{0.156}{0.006} & 0.83 \\
$\tau^\star$-pinball & \ms{1.229}{0.026} & \ms{0.369}{0.005} & 0.72 & \ms{0.646}{0.035} & \ms{0.228}{0.010} & 0.97 \\
Point-TPO$^\dagger$ & \ms{1.325}{0.015} & \ms{0.428}{0.004} & 0.72 & \ms{0.621}{0.049} & \ms{0.221}{0.034} & 0.94 \\
\midrule
 & \multicolumn{3}{c}{ETTh2} & \multicolumn{3}{c}{} \\
\cmidrule(lr){2-4}
Pinball & \ms{0.475}{0.007} & \ms{0.185}{0.001} & 0.49 & & & \\
Pinball, $2\times$ & \ms{0.486}{0.017} & \ms{0.190}{0.003} & 0.51 & & & \\
Fine-tune, DPO & \ms{0.518}{0.009} & \ms{0.193}{0.003} & 0.55 & & & \\
Fine-tune, direct & \ms{0.517}{0.008} & \ms{0.194}{0.003} & 0.54 & & & \\
$\tau^\star$-pinball & \ms{0.594}{0.036} & \ms{0.236}{0.009} & 0.83 & & & \\
Point-TPO$^\dagger$ & \ms{0.571}{0.008} & \ms{0.222}{0.009} & 0.70 & & & \\
\bottomrule
\end{tabular}
}
\end{table}

\subsection{Fixed readouts: the price, and who recovers it}
\label{sec:fixed}

The price of a fixed readout is large where the critical ratio is extreme. Ordering the calibrated
median instead of querying $\tstar$ costs 43\% of the fixed consumer's cost on Energy, 51\% on
Electricity, 41\% on ETTh2 and 7\% on Retail (Table~\ref{tab:fixed}, first and last rows). The observed fixed/adaptive
ratios on Energy, Electricity and Retail, $1.76\times$, $2.02\times$ and $1.07\times$, sit below the Gaussian values of
Corollary~\ref{cor:price} ($2.44\times$, $2.44\times$, $1.26\times$), as expected for forecasts that are not
exactly Gaussian or exactly calibrated; on ETTh2 the ratio ($1.70\times$) is slightly above the Gaussian value ($1.60\times$),
which is a reference point, not a bound.

\paragraph{Moving the adaptation to the producer recovers the whole price.}
All three rules below act on the producer's side: the consumer still orders whatever is published as
the median, and the producer chooses that number using the cost ratio. On Energy, Retail and Electricity, $\tstar$-pinball, the blend and ACI each recover 96--110\% of
the price, i.e.\ they match the adaptive consumer reading a calibrated model. On ETTh2,
$\tstar$-pinball and ACI recover 99--100\% but the blend only 46\%: on the low-running validation
period the median beats $\tstar$, so validation sets $\lambda\le0.4$. ACI is best on
Retail and Electricity (lower than $\tstar$-pinball in 5/5 seeds on Electricity); the three are within
noise of each other on Energy, where validation sets ACI's step to zero (so ACI simply publishes the
calibrated $\tstar$ quantile) and the blend weight near one.

\paragraph{Cost-aware fine-tunes recover it if they target the consumed label.}
With the tail-weighted multi-quantile cost, the fine-tunes recover 34--40\%
(DPO form) and 40--46\% (direct form) of the price on Energy, Retail and Electricity and only 5--10\%
on ETTh2, and lose to $\tstar$-pinball in 5/5 seeds on all four datasets. Their medians move toward $\tstar$ but stop well short (coverage 0.72 against a
target of 0.91 on Energy; 0.67--0.68 against 0.91 on Electricity; 0.54--0.55 against 0.83 on ETTh2).
Averaging the three best configurations on validation, or all eight, gives no more
(Table~\ref{tab:selection}). The composite cost has the same
per-head minimizer as $\tstar$-pinball, but it weights each head by $w(q)(\alpha_q^-+\alpha_q^+)$; with the
tail-heavy weights of the original objective the median, the only head a fixed consumer reads, receives 0.2\%
of the weight on Energy, ETTh1, ETTh2 and Electricity and 1.2\% on Retail. Replacing the cost by the
median's newsvendor cost removes the handicap (Table~\ref{tab:revision}): the median-targeted
fine-tune recovers 101--102\% of the price on Energy and ETTh2, 96--97\% on Retail and Electricity, in both
forms, with median coverage 0.91--0.93 against $\tstar=0.909$ on Energy and Electricity. It is not distinguishable from
$\tstar$-pinball on Energy and Retail (bootstrap intervals spanning zero) and is 3\% worse on
Electricity (Table~\ref{tab:bootstrap}). Doubling the learning rate of the multi-quantile fine-tune
moves it only from 42\% to 47\% (Energy) and from 41\% to 52\% (Electricity): the weighting, not the
budget, is what held it back. Nothing here requires a preference objective; what matters is which
label is trained toward which coverage.

\begin{table}[t]
\centering
\caption{\textbf{Revision experiments}: holdout fixed-readout cost (mean $\pm$ std over 5 seeds), with
the baselines replayed under the same seeds (replayed costs differ from Table~\ref{tab:fixed} by at most
0.004). Median-targeted fine-tunes optimize the newsvendor cost
of the median head only. The temperature and learning-rate variants use $(w_{\mathrm{aux}},
\lambda_{\mathrm{cal}})=(0,0)$, the configuration validation selects on Energy and Electricity.}
\label{tab:revision}
\small
\resizebox{\textwidth}{!}{\begin{tabular}{@{}lccccc@{}}
\toprule
Fixed-readout cost & Energy & Retail & ETTh1 & ETTh2 & Electricity \\
\midrule
Pinball (replayed) & \ms{2.870}{0.093} & \ms{1.180}{0.017} & \ms{0.321}{0.024} & \ms{0.807}{0.070} & \ms{1.524}{0.065} \\
$\tau^\star$-pinball (replayed) & \ms{1.638}{0.021} & \ms{1.106}{0.012} & \ms{0.400}{0.034} & \ms{0.477}{0.012} & \ms{0.759}{0.008} \\
ACI (replayed) & \ms{1.633}{0.022} & \ms{1.095}{0.008} & \ms{0.297}{0.013} & \ms{0.475}{0.005} & \ms{0.744}{0.008} \\
Composite fine-tune, DPO (replayed) & \ms{2.374}{0.054} & \ms{1.155}{0.015} & \ms{0.294}{0.010} & \ms{0.773}{0.030} & \ms{1.219}{0.029} \\
Composite fine-tune, direct (replayed) & \ms{2.348}{0.053} & \ms{1.145}{0.012} & \ms{0.294}{0.008} & \ms{0.789}{0.043} & \ms{1.210}{0.025} \\
\midrule
\textbf{Median-targeted fine-tune, DPO} & \ms{1.614}{0.012} & \ms{1.106}{0.009} & \ms{0.411}{0.030} & \ms{0.467}{0.008} & \ms{0.779}{0.013} \\
\textbf{Median-targeted fine-tune, direct} & \ms{1.615}{0.013} & \ms{1.106}{0.010} & \ms{0.432}{0.027} & \ms{0.467}{0.009} & \ms{0.784}{0.013} \\
\midrule
Composite, DPO, $\beta=2$ & \ms{2.418}{0.054} & -- & -- & -- & \ms{1.246}{0.042} \\
Composite, DPO, $\beta=5$ & \ms{2.473}{0.053} & -- & -- & -- & \ms{1.271}{0.045} \\
Composite, DPO, $2\times$ learning rate & \ms{2.291}{0.032} & -- & -- & -- & \ms{1.122}{0.022} \\
Composite, direct, $2\times$ learning rate & \ms{2.287}{0.048} & -- & -- & -- & \ms{1.125}{0.021} \\
\midrule
Median coverage, median-targeted direct & 0.92 & 0.70 & 0.99 & 0.86 & 0.93 \\
Mean DPO weight $\bar w$, $\beta=2$ & 0.79 & -- & -- & -- & 0.82 \\
Mean DPO weight $\bar w$, $\beta=5$ & 0.63 & -- & -- & -- & 0.72 \\
\bottomrule
\end{tabular}
}
\end{table}

\begin{table}[t]
\centering
\caption{\textbf{Uncertainty over time.} Paired holdout differences with 95\% moving-block bootstrap
intervals: per-window differences are averaged over seeds and resampled in blocks of 8 consecutive
windows (48 hours) within each series, 4000 times, on the replayed runs of Table~\ref{tab:revision}. In brackets, seeds (of 5) in which the first
method is lower.}
\label{tab:bootstrap}
\small
\resizebox{\textwidth}{!}{\begin{tabular}{@{}lccccc@{}}
\toprule
Contrast (first $-$ second) & Energy & Retail & ETTh1 & ETTh2 & Electricity \\
\midrule
\shortstack[l]{Composite fine-tune: DPO $-$ direct\\{\scriptsize\strut}} & \shortstack{$+0.026$ (0/5)\\{\scriptsize $[+0.014, +0.038]$}} & \shortstack{$+0.009$ (2/5)\\{\scriptsize $[+0.001, +0.020]$}} & \shortstack{$-0.000$ (3/5)\\{\scriptsize $[-0.001, +0.001]$}} & \shortstack{$-0.016$ (4/5)\\{\scriptsize $[-0.021, -0.012]$}} & \shortstack{$+0.009$ (0/5)\\{\scriptsize $[+0.005, +0.012]$}} \\ \addlinespace
\shortstack[l]{Median-targeted: DPO $-$ direct\\{\scriptsize\strut}} & \shortstack{$-0.002$ (4/5)\\{\scriptsize $[-0.009, +0.007]$}} & \shortstack{$+0.001$ (1/5)\\{\scriptsize $[+0.000, +0.002]$}} & \shortstack{$-0.021$ (5/5)\\{\scriptsize $[-0.023, -0.020]$}} & \shortstack{$-0.001$ (2/5)\\{\scriptsize $[-0.005, +0.004]$}} & \shortstack{$-0.005$ (5/5)\\{\scriptsize $[-0.007, -0.002]$}} \\ \addlinespace
\shortstack[l]{Median-targeted direct $-$ $\tau^\star$-pinball\\{\scriptsize\strut}} & \shortstack{$-0.023$ (5/5)\\{\scriptsize $[-0.048, +0.002]$}} & \shortstack{$-0.001$ (3/5)\\{\scriptsize $[-0.008, +0.008]$}} & \shortstack{$+0.033$ (1/5)\\{\scriptsize $[+0.029, +0.036]$}} & \shortstack{$-0.010$ (3/5)\\{\scriptsize $[-0.023, +0.002]$}} & \shortstack{$+0.025$ (0/5)\\{\scriptsize $[+0.019, +0.032]$}} \\ \addlinespace
\shortstack[l]{Composite direct $-$ $\tau^\star$-pinball\\{\scriptsize\strut}} & \shortstack{$+0.710$ (0/5)\\{\scriptsize $[+0.267, +1.178]$}} & \shortstack{$+0.039$ (0/5)\\{\scriptsize $[+0.020, +0.066]$}} & \shortstack{$-0.105$ (5/5)\\{\scriptsize $[-0.125, -0.084]$}} & \shortstack{$+0.312$ (0/5)\\{\scriptsize $[+0.206, +0.416]$}} & \shortstack{$+0.452$ (0/5)\\{\scriptsize $[+0.364, +0.549]$}} \\ \addlinespace
\shortstack[l]{ACI $-$ $\tau^\star$-pinball\\{\scriptsize\strut}} & \shortstack{$-0.005$ (3/5)\\{\scriptsize $[-0.070, +0.047]$}} & \shortstack{$-0.012$ (4/5)\\{\scriptsize $[-0.026, +0.001]$}} & \shortstack{$-0.102$ (5/5)\\{\scriptsize $[-0.119, -0.084]$}} & \shortstack{$-0.002$ (3/5)\\{\scriptsize $[-0.021, +0.016]$}} & \shortstack{$-0.015$ (5/5)\\{\scriptsize $[-0.021, -0.008]$}} \\ \addlinespace
\shortstack[l]{Composite DPO $-$ ACI\\{\scriptsize\strut}} & \shortstack{$+0.742$ (0/5)\\{\scriptsize $[+0.282, +1.209]$}} & \shortstack{$+0.060$ (0/5)\\{\scriptsize $[+0.033, +0.096]$}} & \shortstack{$-0.003$ (3/5)\\{\scriptsize $[-0.015, +0.009]$}} & \shortstack{$+0.298$ (0/5)\\{\scriptsize $[+0.194, +0.403]$}} & \shortstack{$+0.475$ (0/5)\\{\scriptsize $[+0.388, +0.574]$}} \\ \addlinespace
\shortstack[l]{DPO $\beta=5$ $-$ direct\\{\scriptsize\strut}} & \shortstack{$+0.125$ (0/5)\\{\scriptsize $[+0.073, +0.173]$}} & -- & -- & -- & \shortstack{$+0.061$ (0/5)\\{\scriptsize $[+0.050, +0.072]$}} \\ \addlinespace
\shortstack[l]{DPO $-$ direct, both at $2\times$ lr\\{\scriptsize\strut}} & \shortstack{$+0.004$ (3/5)\\{\scriptsize $[-0.004, +0.012]$}} & -- & -- & -- & \shortstack{$-0.003$ (3/5)\\{\scriptsize $[-0.006, -0.000]$}} \\ \addlinespace
\bottomrule
\end{tabular}
}
\end{table}

\paragraph{Under drift, moving all the way to $\tstar$ overshoots.}
ETTh1 drifts downward after the training period: the calibrated median already covers 0.71 of holdout
outcomes. Training the median at $\tstar$ therefore over-orders (coverage 0.97) and is 24\% worse than
the plain median; the median-targeted fine-tune, which does the same thing from a pretrained start,
over-orders even more (coverage 0.98--0.99; cost 0.41--0.43). The multi-quantile fine-tunes are lowest
(0.294), with medians at coverage 0.83, but for the reason that held them back elsewhere: they stop
short. That is an accident of their weighting, not a property one can rely on. ACI, which adjusts the
published level from recent outcomes, ties them (difference $-0.003$, bootstrap interval
$[-0.015,+0.009]$) without training. The blend, whose single weight is fixed on a validation period
that drifted differently, does not. We tested before the final run, with a kill test whose criterion
was written down in advance (not publicly registered), whether this is a robustness gain: fine-tuning had to beat ACI, the
blend and $\tstar$-pinball on at least two shifted datasets in 4/5 seeds, and its advantage had to
not simply track how low the holdout outcomes ran. It failed on both counts
(Appendix~\ref{app:h1}). Under drift we recommend producer-side ACI.

\paragraph{Across cost ratios.}
The cost ratios above are modelling assumptions, so we reran every method at
$\alpha\in\{1/3,1,3,10,19\}$ ($\tstar$ from 0.25 to 0.95) on the four original datasets, 5 seeds each, with the
protocol unchanged (Appendix~\ref{app:alpha}). The rerun reproduces the results above at the
benchmarks' own ratios, and at $\alpha=1$, where the two consumers coincide, the price is zero and
$\tstar$-pinball returns pinball's cost exactly. The price grows with the distance of $\tstar$ from
$\tfrac12$, from 5--13\% of pinball's fixed-readout cost at $\tstar=0.75$ to 46--67\% at $0.95$, and it
is as asymmetric as the outcome distribution: at $\tstar=0.25$ it is 24--25\% on Energy and Electricity
but 5\% on Retail. Wherever the price is at least 10\% of pinball's cost, $\tstar$-pinball, the blend
and ACI recover 94--108\% of it and the median-targeted fine-tune 88--121\%, and the predicted price
(Eq.~(\ref{eq:price}) on validation) is within a factor of 0.73--1.28 of the realized one. The
multi-quantile fine-tune's share is not a property of the method: it ranges from $-6\%$
(Electricity, $\alpha=1/3$) to 92\% (Retail, $\alpha=10$), and on Retail it also depends on
which configuration validation selects (Appendix~\ref{app:selection}). On ETTh1 drift dominates at every ratio: the adaptive consumer is worse than the
plain median at $\alpha=3$ and 10, ACI is best or tied at every $\alpha\ge1$ (13\% below pinball even at
$\alpha=1$, where there is no asymmetry to correct), and the median-targeted fine-tune is the worst
method at $\alpha=3$ and 10.

\subsection{The preference objective is direct minimization with a brake}
\label{sec:objective}

\begin{table}[t]
\centering
\caption{\textbf{DPO form vs.\ direct form} of the cost-aware fine-tune, each with its own
validation-selected configuration, identical initialization, batches and budget. Top: paired holdout
difference in fixed-readout cost (DPO minus direct) and seeds in which DPO is lower. Bottom: the
per-sample gradient weight of the DPO term relative to the direct term,
$w_i=2\sigma(-\beta\Delta_i/s)$, logged at every fine-tuning step of the selected configurations
($w=1$ means the two gradients coincide).}
\label{tab:dpo}
\small
\resizebox{\textwidth}{!}{\begin{tabular}{@{}lccccc@{}}
\toprule
 & Energy & Retail & ETTh1 & ETTh2 & Electricity \\
\midrule
Fixed-readout cost, DPO $-$ direct & $+0.0236 \pm 0.0062$ & $+0.0090 \pm 0.0183$ & $-0.0007 \pm 0.0016$ & $-0.0163 \pm 0.0222$ & $+0.0062 \pm 0.0032$ \\
Seeds where DPO is lower & 0/5 & 2/5 & 3/5 & 4/5 & 0/5 \\
\midrule
Mean weight $\bar w$ [min, max over steps] & 0.939 [0.890, 1.018] & 0.980 [0.958, 1.003] & 0.974 [0.920, 1.036] & 0.984 [0.925, 1.046] & 0.936 [0.893, 1.032] \\
Per-sample $w_i$, 5th--95th pct.\ range & [0.47, 1.11] & [0.76, 1.07] & [0.49, 1.34] & [0.48, 1.31] & [0.32, 1.15] \\
\bottomrule
\end{tabular}
}
\end{table}

Table~\ref{tab:dpo} isolates the objective. With each form tuned on validation, direct minimization
is lower in 5/5 seeds on Energy and Electricity, the two are tied on ETTh1 and split across seeds on Retail (DPO lower in 2/5), and the DPO
form is lower on ETTh2 ($-0.016$, 4/5 seeds, 2\% of cost). Fixing the configuration instead of selecting it gives the same picture with
both signs (Appendix~\ref{app:grid}): in some cells DPO is lower in 4--5 of 5 seeds (most often with
the calibration penalty on), in others direct is, and the largest mean difference in any cell is
1.0\% of cost on Energy, 0.4\% on Retail, 2.8\% on ETTh1, 2.5\% on ETTh2 and 0.5\% on Electricity. The block
bootstrap (Table~\ref{tab:bootstrap}) confirms that the selected DPO form is worse on Energy, Retail
and Electricity and better on ETTh2, with intervals excluding zero, and tied on ETTh1. For comparison, the selected
fine-tunes trail $\tstar$-pinball by 43--45\% on Energy, 60\% on Electricity and 62--65\% on ETTh2 (20--64\% with a larger transformer or an LSTM;
Appendix~\ref{app:xl}). The objective is a
second-order choice; the target is the first-order one.

\paragraph{Why.}
Write $\Delta_i=C_{\mathrm{ref},i}-C_{\theta,i}$. The DPO term's gradient with respect to $C_{\theta,i}$ is
$\tfrac{\beta}{s}\sigma(-\beta\Delta_i/s)$, the direct term's is $\tfrac{\beta}{s}\cdot\tfrac12$, and their
ratio is $w_i=2\sigma(-\beta\Delta_i/s)$. At initialization $\Delta_i=0$ and $w_i=1$. During training,
DPO down-weights samples on which the policy already beats the reference, a soft version of
``stop improving what is already better''. With $\beta=0.5$ and costs normalized by their batch mean,
the batch-average weight stays between 0.89 and 1.05 across all steps, seeds and datasets
(Table~\ref{tab:dpo}, bottom); individual samples are reweighted more (5th--95th percentile range
0.32--1.34). Because AdamW normalizes the gradient's scale, a uniform rescaling would have little
effect; what remains is the reweighting, which slows progress on exactly the samples where the policy
has already moved (Figure~\ref{fig:dpoweight}, Appendix~\ref{app:figs}). Three experiments test this
reading (Table~\ref{tab:revision}).
\emph{Temperature.} Raising $\beta$ strengthens the brake (mean weight 0.94, 0.79, 0.63 at $\beta=0.5$, 2,
5 on Energy) and the loss grows with it: DPO minus direct is $+0.026$, $+0.070$ and $+0.125$ on Energy,
and $+0.009$, $+0.036$ and $+0.061$ on Electricity. With a larger transformer or an LSTM it vanishes (Appendix~\ref{app:xl}).
\emph{Learning rate.} At twice the learning rate both forms improve and the gap disappears ($+0.004$
on Energy, interval spanning zero; $-0.003$ on Electricity, interval just excluding zero in DPO's
favour): the brake matters only while the
fine-tune is still moving toward its target.
\emph{Overshoot.} When moving less is better, the brake helps. On ETTh1 the median-targeted fine-tune
overshoots, and its DPO form is lower than its direct form in 5/5 seeds ($-0.021$, interval
$[-0.023,-0.020]$, a 5\% difference); on Electricity, where its median also overshoots
slightly (coverage 0.93 against 0.909), DPO is lower in 5/5 seeds as well ($-0.005$).
On ETTh2 the composite DPO form is lower in every grid cell (Appendix~\ref{app:grid}). Replaying two
seeds at configuration $(0,0)$ shows why: its median moves 4--22\% less than the direct form's from the
shared reference, and in the quarter of holdout windows where outcomes run highest, the direct form
lowers or barely raises the order while the DPO form keeps more of the reference's (higher) order.
Part of what the fine-tune learns does not transfer to the holdout, and the brake damps it.
The cost-ratio sweep repeats the pattern: without drift the selected DPO form is lower in at most 1 of 5
seeds in 11 of 15 cells, with margins of at most 1.6\% of pinball's cost either way; on ETTh1 it is lower in 5/5
seeds at $\alpha=10$ and 19.
The preference term is therefore neither better nor worse in general: it is direct cost minimization
with a brake on improvement over the reference, which helps exactly when stopping early helps. If
stopping early is wanted, ACI does it explicitly, from observed outcomes, without retraining. A preference objective is principled in the setting we do not study: costs unknown,
only comparisons observed.

\subsection{Can the price be predicted before deployment?}
\label{sec:price}

\begin{table}[t]
\centering
\caption{\textbf{Predicted vs.\ realized price} of a median readout for calibrated pinball. Predicted:
Eq.~(\ref{eq:price}) evaluated on the model's own interpolated quantile function, averaged over
windows. Realized: cost of ordering the median minus cost of ordering the interpolated $\tstar$
quantile.}
\label{tab:price}
\small
\resizebox{\textwidth}{!}{\begin{tabular}{@{}lccccc@{}}
\toprule
Pinball (calibrated) & Energy & Retail & ETTh1 & ETTh2 & Electricity \\
\midrule
Validation: realised price & \ms{1.795}{0.162} & \ms{0.024}{0.007} & \ms{-0.164}{0.046} & \ms{-0.117}{0.087} & \ms{0.871}{0.061} \\
Validation: predicted price & \ms{2.125}{0.048} & \ms{0.030}{0.002} & \ms{0.248}{0.006} & \ms{0.335}{0.016} & \ms{0.973}{0.017} \\
Validation: median coverage & 0.48 & 0.63 & 0.80 & 0.73 & 0.51 \\
\midrule
Test: realised price & \ms{1.236}{0.089} & \ms{0.077}{0.011} & \ms{-0.084}{0.054} & \ms{0.332}{0.069} & \ms{0.770}{0.072} \\
Test: predicted price & \ms{1.902}{0.037} & \ms{0.063}{0.010} & \ms{0.237}{0.006} & \ms{0.297}{0.014} & \ms{0.958}{0.028} \\
Test: median coverage & 0.54 & 0.51 & 0.71 & 0.49 & 0.54 \\
\bottomrule
\end{tabular}
}
\end{table}

Corollary~\ref{cor:price} turns the calibrated forecast into a screen: compute the price, and fix the
interface only if it is large. Table~\ref{tab:price} tests it. On validation, the prediction gets the
order right and overestimates by 12\% (Electricity), 18\% (Energy) and 28\% (Retail): the forecasts
are slightly too wide between the median and $\tstar$. On the holdout, Energy's error grows to 54\%,
because its median coverage drifts to 0.54 and part of the price is paid by the drift itself. On
ETTh1 the realized price is negative (the median beats $\tstar$) while the prediction is positive.
ETTh2 fails the same way on its low-running validation period and recovers on the holdout (0.89).
That failure is expected: the identity prices a forecast whose quantiles are the truth, and under
drift they are not. The screen is useful for deciding whether a fixed readout is expensive under the
conditions the forecast was calibrated for; it is not a forecast of the price under drift.

\paragraph{A pretrained foundation model.}
We checked the consumer-side claims on a frozen, zero-shot Chronos-T5-small~\citep{ansari2024chronos} read on the same windows and cost ratios
(Appendix~\ref{app:fm}). The price of a median readout is 38--40\% of the fixed consumer's cost on
ETTh1, ETTh2 and Electricity, 22\% on Energy and 2\% on Retail. On the four datasets where it exceeds 10\%, producer-side ACI
recovers all of it (100--113\%) and Eq.~(\ref{eq:price}) predicts 0.64--0.78 of it on the holdout.

\subsection{Alignment changes what labels mean}
\label{sec:labels}

\begin{table}[t]
\centering
\caption{What predicts a fixed consumer's cost? Spearman correlation, across six methods $\times$ five
seeds per dataset ($n=30$), between holdout fixed-readout cost and (top) the distance of the median's
coverage from $\tstar$, (bottom) the average calibration error over the seven levels.}
\label{tab:coverage}
\small
\begin{tabular}{@{}lccccc@{}}
\toprule
Spearman correlation with fixed-readout cost & Energy & Retail & ETTh1 & ETTh2 & Electricity \\
\midrule
$|\tau^\star - \text{coverage of the median}|$ & $+0.83$ & $+0.87$ & $+0.87$ & $+0.93$ & $+0.98$ \\
Average calibration error (7 levels) & $-0.77$ & $-0.42$ & $+0.14$ & $-0.63$ & $-0.94$ \\
\bottomrule
\end{tabular}

\end{table}

Lemma~\ref{lem:regret} says that a fixed consumer's regret is determined by the coverage of the label
it reads, and Remark~\ref{rem:tails} that average calibration is the wrong summary.
Table~\ref{tab:coverage} confirms both. The distance of the median's coverage from $\tstar$ ranks the
methods' fixed-readout costs almost perfectly ($\rho=0.83$--$0.98$). Average calibration error does
not, and on every dataset but ETTh1 it is \emph{negatively} correlated (strongly on Energy, ETTh2 and
Electricity): the better calibrated
a model, the worse it serves a fixed consumer (Figure~\ref{fig:coverage}).

Every method that helps a fixed consumer does so by miscalibrating the consumed label
(Corollary~\ref{cor:fixed}). The fine-tunes' ``median'' covers 0.54--0.55 of outcomes on ETTh2, 0.59--0.62 on Retail, 0.67--0.72
on Energy and Electricity, and 0.83 on ETTh1; the median-targeted fine-tunes' and $\tstar$-pinball's cover 0.70--0.99
(Table~\ref{tab:adaptive}). Anyone who later queries the model as if its labels meant coverage, for
example to set a 95\% service level, gets something else (Lemma~\ref{lem:regret}). This is unavoidable for a fixed consumer and harmless if
it is documented: ship the label-to-coverage map estimated on validation with the model.

\section{Discussion}
\label{sec:discussion}

\paragraph{Guidance.}
Table~\ref{tab:guidance} summarizes what to train; no cell needs a preference objective.

\begin{table}[t]
\centering
\caption{What to train, by consumer and conditions.}
\label{tab:guidance}
\footnotesize
\begin{tabular}{@{}p{0.38\linewidth}p{0.55\linewidth}@{}}
\toprule
Situation & Recommendation \\
\midrule
Consumer can query any level & Calibrated quantile regression; query $\tstar$ (Cor.~\ref{cor:adaptive}). \\
Fixed label, producer knows costs & First compute the price (Eq.~\ref{eq:price}). If it matters,
publish under that label the $\tstar$ quantile of a calibrated model, or train that label at
$\tstar$. \\
Fixed label, drift suspected & Producer-side ACI on the calibrated forecast (needs outcome feedback). \\
Fixed label, producer does not know costs & None of these apply; the price is paid. \\
Several consumers, one label & Pinball at the pooled critical ratio $\sum c_u/\sum(c_u+c_o)$. \\
Any aligned model & Publish the label-to-coverage map; do not reuse labels as coverage. \\
Costs unknown, only preferences & Outside this study; the setting where preference learning is
principled. \\
\bottomrule
\end{tabular}
\end{table}

\paragraph{Multi-period decisions.}
In a base-stock simulation with lead times $L\in\{0,3,7\}$ (Appendix~\ref{app:basestock}) the newsvendor
results carry over under backlogging. On ETTh2 and Electricity the price is 38--56\% at every lead time;
$\tstar$-pinball and ACI recover nearly all of it and the composite fine-tunes 18--40\%. Under lost sales the
$\tstar$ quantile is the wrong order level once $L\geq3$ (costing up to 80\% more than the median), and only a
consumer that tunes its own readout avoids the loss. Which quantile to read belongs to the consumer.

\paragraph{Limitations.}
Five univariate benchmarks (two from the ETT family), small transformers ($\sim$0.5M parameters; a 13.5M transformer and an LSTM in Appendix~\ref{app:xl}) and
newsvendor and base-stock decisions without fixed order costs or capacity limits; the foundation-model check covers one frozen model and only the consumer-side claims.
The fine-tune is studied with two costs and a 600-step budget; the temperature and learning-rate checks
cover two datasets and the ETTh2 replay two seeds. The bootstrap captures variation within one holdout
period, not across periods. Point-TPO uses a different budget. The predicted price uses a coarse
seven-level quantile function. The cost-ratio sweep covers four datasets and does not
retune the multi-quantile cost's weights per ratio.

\section{Conclusion}
\label{sec:conclusion}

Whether a decision-aligned probabilistic forecast is useful depends on the consumer, not on the
objective. A consumer that can query the critical ratio needs a calibrated forecast. A consumer
that reads a fixed label pays a price that can be computed in advance, and recovers it with
critical-ratio quantile regression, a validation-tuned blend or adaptive conformal recalibration.
A cost-aware fine-tune reaches the same cost when, and only when, its cost targets the label the
consumer reads. A DPO-style objective behaved as direct cost minimization with a brake,
worth a few percent either way and less than the choice of target.

\makeatletter
\if@accepted
\section*{Acknowledgments}
This work was supported by national funds through FCT (Funda\c{c}\~{a}o para a Ci\^{e}ncia e a
Tecnologia), under the projects: UID/04152/2025 -- Centro de Investiga\c{c}\~{a}o em Gest\~{a}o de
Informa\c{c}\~{a}o (MagIC)/NOVA IMS (2025-01-01 to 2028-12-31), DOI: \url{10.54499/UID/04152/2025};
and UID/PRR/04152/2025 (2025-01-01 to 2026-06-30), DOI: \url{10.54499/UID/PRR/04152/2025}.
\fi
\makeatother

\section*{Broader impact statement}
This work evaluates training objectives for forecasts used in inventory and energy decisions. We do
not foresee direct negative societal impact. The main practical risk we identify is silent: a model
trained for one consumer, whose labels no longer denote coverage, reused by another.

\section*{Use of large language models}
In this work, we used generative AI tools to implement the model, the training objectives and the
experiment harness, to execute and aggregate the reported runs, and to assist with data analysis,
including the decision simulations.
We additionally used them for editing and for drafting portions of the manuscript.
We did not use generative AI tools to generate synthetic datasets or to formulate the theoretical
results: the research questions, the propositions and their proofs, and the experimental design
decisions are the authors' own.
We have reviewed all AI-assisted work. Every number reported in this paper was checked against the
released experiment outputs, and the accompanying code was reviewed and tested by the authors.
We take responsibility for the final content of this work, including text, claims and artifacts
produced with the aid of generative AI.

\section*{Reproducibility}
Code for every experiment, including the table generator that produces every number in
Tables~\ref{tab:fixed}--\ref{tab:price} from the raw result files, is available from the authors
and will be released publicly with the published version. All datasets are public.

\bibliography{references,references_resubmission}
\bibliographystyle{tmlr}

\appendix

\section{Proofs}
\label{app:proofs}

\paragraph{Lemma~\ref{lem:regret}.}
$\E\,c(a,Y)=(c_u+c_o)\,\E\rho_{\tstar}(Y-a)$ with $\rho_\tau(u)=u(\tau-\mathbb{1}[u<0])$, and
$\E\rho_\tau(Y-a)=\E(Y-a)_+-(1-\tau)(\E Y-a)$. For $a=Q(r)$, $\E(Y-Q(r))_+=\int_r^1(Q(u)-Q(r))\,du$, so
the expected cost is $(c_u+c_o)\big[\int_r^1Q(u)\,du+(r-\tstar)Q(r)-(1-\tstar)\E Y\big]$. Subtracting the
same expression at $r=\tstar$ gives $(c_u+c_o)\big[\int_r^{\tstar}Q(u)\,du+(r-\tstar)Q(r)\big]
=(c_u+c_o)\int_r^{\tstar}(Q(u)-Q(r))\,du$. Since $G'=Q$, this equals $G(\tstar)-G(r)-G'(r)(\tstar-r)$, and $G$ is
convex because $Q$ is increasing. \hfill$\square$

\paragraph{Gaussian price (Corollary~\ref{cor:price}).}
For $Y\sim\mathcal N(\mu,\sigma^2)$, $\E\,c(Q(\tstar),Y)=(c_u+c_o)\sigma\varphi(z^\star)$ and
$\E\,c(\mu,Y)=(c_u+c_o)\sigma\varphi(0)$, so the price is $(c_u+c_o)\sigma(\varphi(0)-\varphi(z^\star))$ and
the fixed/adaptive ratio is $\varphi(0)/\varphi(z^\star)$.

\paragraph{Remark~\ref{rem:tails}.}
Expand $Q(u)-Q(r)=Q'(r)(u-r)+O((u-r)^2)$ and integrate from $r$ to $\tstar$:
$D=\tfrac12Q'(r)(\tstar-r)^2+O(|\tstar-r|^3)$, with $Q'(r)=1/f(Q(r))$.

\paragraph{Numerical verification.}
The identity, the Gaussian closed form and the expansion are checked against direct numerical
integration of the expected cost (68 cases over five distributions and three cost ratios) in the
released test suite.

\section{Architecture, data and protocol details}
\label{app:protocol}

\paragraph{Model.}
Patch length 16, hidden size 128, 4 heads, 2 encoder layers, seven quantile heads built from a median
head and Softplus increments. AdamW (weight decay 0.01), learning rate $10^{-4}$ ($5\times10^{-5}$ for fine-tuning), batch
size 32. Fine-tunes: $\beta=0.5$, horizon discount $\gamma=0.95$, per-quantile costs
$\alpha_q^-=\alpha q/(1-q)$ for $q>\tfrac12$, $\alpha_q^+=\alpha(1-q)/q$ for $q<\tfrac12$, $(\alpha,1)$ at the
median, and quantile weights $w(q)\propto(2|q-\tfrac12|)^2+0.1$ (Energy, ETTh1, ETTh2, Electricity) or
$\propto q^2$ (Retail).

\paragraph{Data.}
\emph{Energy}: UCI Individual Household Electric Power Consumption, hourly, 100 sequential weekly
segments; the split is by segment and therefore chronological. \emph{Retail}: UCI Online Retail II,
cancellations removed, daily revenue for the 16 largest countries (604 days). \emph{ETTh1}: oil
temperature with HUFL/HULL covariates, one continuous series. \emph{ETTh2}: the same variables from
the second transformer of the ETT collection. \emph{Electricity}: 40 evenly strided
clients, first 2016 hours. Calendar sine/cosine features throughout.

\paragraph{Selected configurations.}
Table~\ref{tab:selected} lists every choice made on validation, per seed (seeds in the order
42, 123, 456, 789, 2024).

\begin{table}[h]
\centering
\caption{Validation-selected configurations.}
\label{tab:selected}
\small
\resizebox{\textwidth}{!}{\begin{tabular}{@{}lccc@{}}
\toprule
Dataset & Fine-tune $(w_{\mathrm{aux}},\lambda_{\mathrm{cal}})$ per seed (DPO / direct) & Blend $\lambda$ & ACI $\eta$ \\
\midrule
Energy & \shortstack{(0,0) (0,0) (0,0) (0,0) (0,0)\\(0,0) (0,0) (0,0) (0,0) (0,0)} & 1, 0.8, 1, 1, 0.9 & 0, 0, 0, 0, 0 \\
Retail & \shortstack{(0.5,0.1) (0.5,0.1) (0.5,0.1) (0.1,0) (0,0)\\(0.5,0.1) (0.5,0.1) (0,0) (0.1,0) (0,0)} & 1.2, 1, 0.9, 1, 1.2 & 0.1, 0.1, 0.05, 0.1, 0.05 \\
ETTh1 & \shortstack{(0.5,0.1) (0.5,0) (0.5,0.1) (0.5,0.1) (0.5,0)\\(0.5,0.1) (0.5,0) (0.5,0.1) (0.5,0.1) (0.5,0)} & 0.2, 0.2, 0, 0, 0 & 0.05, 0.05, 0.05, 0.05, 0.05 \\
ETTh2 & \shortstack{(0.5,0) (0.5,0.1) (0,0) (0.3,0) (0.1,0)\\(0.5,0) (0.5,0.1) (0,0) (0.3,0) (0.3,0)} & 0.4, 0.2, 0.4, 0.3, 0 & 0.02, 0.05, 0.02, 0.02, 0.05 \\
Electricity & \shortstack{(0,0) (0,0) (0,0) (0,0) (0,0)\\(0,0) (0,0) (0,0) (0,0) (0,0)} & 0.9, 0.8, 1, 1, 0.9 & 0.02, 0.02, 0.02, 0.02, 0.02 \\
\bottomrule
\end{tabular}
}
\end{table}

\section{Full grid}
\label{app:grid}
Table~\ref{tab:grid} compares the two forms in every cell of the grid, each cell with its own fixed
configuration (no selection).

\begin{table}[h]
\centering
\caption{DPO minus direct, holdout fixed-readout cost, per grid cell (mean over 5 seeds; in brackets,
seeds in which DPO is lower).}
\label{tab:grid}
\small
\begin{tabular}{@{}lccccc@{}}
\toprule
$(w_{\mathrm{aux}},\lambda_{\mathrm{cal}})$ & Energy & Retail & ETTh1 & ETTh2 & Electricity \\
\midrule
(0, 0) & $+0.024$ (0/5) & $-0.000$ (3/5) & $-0.008$ (3/5) & $-0.020$ (5/5) & $+0.006$ (0/5) \\
(0, 0.1) & $-0.015$ (5/5) & $-0.004$ (5/5) & $-0.006$ (5/5) & $-0.003$ (3/5) & $+0.001$ (2/5) \\
(0.1, 0) & $+0.004$ (1/5) & $-0.000$ (3/5) & $-0.007$ (3/5) & $-0.017$ (4/5) & $+0.004$ (1/5) \\
(0.1, 0.1) & $-0.010$ (4/5) & $-0.002$ (3/5) & $-0.005$ (4/5) & $-0.009$ (3/5) & $+0.005$ (1/5) \\
(0.3, 0) & $-0.006$ (4/5) & $-0.001$ (4/5) & $-0.004$ (4/5) & $-0.012$ (4/5) & $+0.003$ (1/5) \\
(0.3, 0.1) & $-0.016$ (5/5) & $+0.000$ (2/5) & $-0.002$ (4/5) & $-0.007$ (3/5) & $+0.005$ (2/5) \\
(0.5, 0) & $-0.008$ (4/5) & $-0.000$ (4/5) & $-0.002$ (4/5) & $-0.012$ (4/5) & $+0.001$ (2/5) \\
(0.5, 0.1) & $-0.016$ (4/5) & $-0.001$ (3/5) & $-0.001$ (3/5) & $-0.008$ (3/5) & $-0.004$ (2/5) \\
\bottomrule
\end{tabular}

\end{table}

\section{Zero-shot foundation model}
\label{app:fm}
Chronos-T5-small~\citep{ansari2024chronos}, frozen, sees up to 512 past target values (no covariates)
and returns the seven quantile levels from 50 sample paths, sorted to prevent crossing. Windows,
normalization, horizon and cost ratios are those of the main study, so costs are in the units of
Table~\ref{tab:fixed}. ACI's step is chosen on validation as before. A frozen model cannot be
fine-tuned, so only the consumer-side quantities are reported (Table~\ref{tab:fm}). Its upper
quantiles under-cover badly on Energy (the 0.95 level covers 0.69 of outcomes), which is why
Eq.~(\ref{eq:price}), which assumes calibration, under-predicts the price there, and why ACI beats
the adaptive consumer. Read at $\tstar$, Chronos is cheaper than every trained model on ETTh1 and
Electricity and far more expensive on Energy; we report it as a check of the consumer-side claims,
not as a forecasting comparison. Chronos conditions on recent levels, so on ETTh1 its median does
not inherit the drift of the trained models and the price is positive.

\begin{table}[h]
\centering
\caption{\textbf{Zero-shot Chronos-T5-small}, holdout newsvendor cost of the fixed (median) and adaptive
($\tstar$ quantile) consumers and of producer-side ACI; the price as \% of the fixed cost; predicted
(Eq.~(\ref{eq:price})) over realized price on validation and holdout; holdout coverage of the median.
On ETTh1 and ETTh2 validation sets ACI's step to zero, so ACI equals the adaptive consumer.}
\label{tab:fm}
\small
\resizebox{\textwidth}{!}{\begin{tabular}{@{}lccccccc@{}}
\toprule
Dataset ($\tstar$) & Fixed & Adaptive & ACI & Price (\%) & Pred./real.\ (val.) & Pred./real.\ (test) & Med.\ cov. \\
\midrule
Energy (0.909) & 3.897 & 3.025 & 2.909 & 22 & 0.60 & 0.64 & 0.48 \\
Retail (0.750) & 1.246 & 1.217 & 1.193 & 2 & 2.66 & 1.23 & 0.56 \\
ETTh1 (0.833) & 0.452 & 0.271 & 0.271 & 40 & 1.07 & 0.76 & 0.47 \\
ETTh2 (0.833) & 0.806 & 0.493 & 0.493 & 39 & 1.08 & 0.70 & 0.46 \\
Electricity (0.909) & 1.077 & 0.663 & 0.633 & 38 & 0.71 & 0.78 & 0.55 \\
\bottomrule
\end{tabular}
}
\end{table}

\section{Robustness of configuration selection}
\label{app:selection}
The multi-quantile fine-tune is selected over eight $(w_{\mathrm{aux}},\lambda_{\mathrm{cal}})$ cells on
validation. On Retail, competing cells differ by 0.1--0.3\% on validation, within rerun-to-rerun
variation, but by about 5\% on the holdout, so the selected cell can change between reruns: it did
for 2 of 5 seeds at $\alpha=3$, giving 59--60\% recovery in the cost-ratio sweep against 34--46\% in
Table~\ref{tab:fixed}.
Table~\ref{tab:selection} therefore reports the share of the price recovered under three rules: the
cell selected on validation, the mean over the three best cells on validation, and the mean over all
eight (no selection). Under every rule the fine-tune recovers well under half of the price, where
$\tstar$-pinball recovers essentially all of it.

\begin{table}[h]
\centering
\caption{Share of the price of a fixed readout recovered by the multi-quantile fine-tune (\%, ratio of
5-seed means, holdout) under three configuration rules. ETTh1: not reported, since its holdout price
is negative.}
\label{tab:selection}
\small
\begin{tabular}{@{}llccccc@{}}
\toprule
Fine-tune & Configuration chosen by & Energy & Retail & ETTh1 & ETTh2 & Electricity \\
\midrule
DPO form & best on validation & 40 & 34 & -- & 10 & 40 \\
 & mean of 3 best on val. & 32 & 41 & -- & 10 & 33 \\
 & mean of all 8 (none) & 19 & 21 & -- & 6 & 21 \\
\addlinespace
Direct form & best on validation & 42 & 46 & -- & 5 & 40 \\
 & mean of 3 best on val. & 32 & 35 & -- & 5 & 33 \\
 & mean of all 8 (none) & 18 & 20 & -- & 3 & 21 \\
\bottomrule
\end{tabular}

\end{table}

\section{Multi-period base-stock simulation}
\label{app:basestock}
\paragraph{Policy and costs.} Each period $t$ the consumer raises its inventory position (on hand plus
on order minus backlog) to a level $S_t$, ordering $q_t=\max(S_t-\mathrm{IP}_t,0)$; the order arrives
$L$ periods later ($L=0$: immediately). Excess stock carries over, which a single-period newsvendor
does not capture. Holding costs 1 per unit left at the end of a period; unmet demand costs $\alpha$ per
unit, the dataset's ratio from the main study, and is either \emph{backlogged} or \emph{lost}. Under
backlogging with independent demand the optimal level is the $\tstar=\alpha/(\alpha+1)$ quantile of
demand over the $L+1$ periods of protection; under lost sales it is not, and the optimal fractile falls
as $L$ grows. On i.i.d.\ Gaussian demand the simulator reproduces the theoretical optimal backlog cost
to three decimals at all three lead times.

\paragraph{Forecasts and consumers.} Every model of the main study is retrained, with the same budgets,
seeds, validation split and grid, on cumulative targets, so that its horizon-$(L+1)$ quantile is a quantile of
lead-time demand rather than a sum of per-step quantiles. Demand is the realized series shifted by its
minimum, so that it is non-negative; the same shift is applied to the forecasts. The simulation runs
over consecutive origins (stride 1) of the validation and holdout periods, starting with on-hand stock
$S_0$ and an empty pipeline; the first $L+1$ periods are a warm-up and are not costed. The fixed
consumer sets $S_t$ at the median, the adaptive consumer at the $\tstar$ quantile, and a \emph{tuned
level} consumer at the level in $\{0.50,0.55,\dots,0.95\}$ that is cheapest on validation. ACI's level is
updated once the lead-time demand it targeted is observed, $L+1$ periods later. The blend weight, ACI's
step and the fine-tune's configuration are chosen on validation separately for each regime and lead time.

\paragraph{Results.} Table~\ref{tab:bs_backlog} reports the backlog regime, Table~\ref{tab:bs_lost} the
lost-sales regime. Under backlogging the single-period pattern holds at every lead time: where the
price exceeds 5\% of the fixed cost, $\tstar$-pinball and ACI recover 90\% of it or more and the
composite fine-tunes recover 18--40\% on Energy (at $L=0$), ETTh2 and Electricity and 65--82\% on Retail,
whose price grows with $L$. The price fades with $L$ on Energy and ETTh1. ETTh1 again carries
holdout drift: in two of five seeds at $L=3$ the adaptive consumer costs more than the fixed one, so
recoveries exceed 100\%. Under lost sales, reading at $\tstar$ cuts cost by 38--55\% at $L=0$ (1\% on Retail) but
raises it by 10--80\% at $L\geq3$ on four of five datasets (3\% on Electricity at $L=3$), and
$\tstar$-pinball and ACI inherit the error. The tuned-level consumer selects 0.50--0.75 at $L\geq3$
(0.50--0.90 at $L=0$) and is never more than 2.3\% above the fixed consumer; at $L=0$, where $\tstar$ is
still about right, ACI or the blend is cheapest. The composite fine-tunes, read at the median, stay
within a few percent of the fixed consumer at $L\geq3$ and are the cheapest method on Energy (2--5\% below
it, 4--5/5 seeds) and on ETTh1 at $L=3$ (13\% below, 5/5 seeds, where the backlog regime shows the same drift
effect); because they move the median little they give up most of the gain at $L=0$. The DPO and direct
forms differ by less than 2\% of the fixed cost in either regime.

\begin{table}[h]
\centering
\caption{\textbf{Base stock, backlog regime.} Price of a fixed (median) readout as \% of the fixed
consumer's holdout cost, and share of it recovered (\%, ratio of 5-seed means). $^\ast$: price at most 5\%
of the fixed cost; the cell shows the method's cost change relative to the fixed consumer (\%) instead.}
\label{tab:bs_backlog}
\small
\resizebox{\textwidth}{!}{\begin{tabular}{@{}llrrrrrrr@{}}
\toprule
 & & & \multicolumn{6}{c}{Share of the price recovered (\%)} \\
\cmidrule(lr){4-9}
Dataset & $L$ & Price (\%) & $\tau^\star$-pin. & Blend & ACI & Med.\ direct & Comp.\ DPO & Comp.\ direct \\
\midrule
Energy & 0 & 44 & 98 & 106 & 105 & 98 & 20 & 21 \\
 & 3 & 13 & 113 & 161 & 101 & 121 & 12 & 8 \\
 & 7 & 5 & 224 & 228 & 98 & 178 & -14 & -14 \\
\addlinespace
Retail & 0 & 4 & $-3^\ast$ & $-4^\ast$ & $-6^\ast$ & $-3^\ast$ & $-3^\ast$ & $-2^\ast$ \\
 & 3 & 12 & 101 & 100 & 97 & 95 & 77 & 82 \\
 & 7 & 17 & 100 & 97 & 90 & 95 & 65 & 68 \\
\addlinespace
ETTh1 & 0 & 38 & 107 & 155 & 182 & 76 & 33 & 38 \\
 & 3 & 23 & 106 & 154 & 171 & 54 & 180 & 176 \\
 & 7 & 3 & $-6^\ast$ & $-24^\ast$ & $-29^\ast$ & $+9^\ast$ & $-25^\ast$ & $-25^\ast$ \\
\addlinespace
ETTh2 & 0 & 52 & 95 & 94 & 129 & 74 & 23 & 23 \\
 & 3 & 44 & 94 & 87 & 106 & 78 & 36 & 40 \\
 & 7 & 38 & 94 & 80 & 99 & 84 & 37 & 36 \\
\addlinespace
Electricity & 0 & 56 & 99 & 103 & 106 & 97 & 23 & 22 \\
 & 3 & 47 & 96 & 98 & 103 & 91 & 18 & 19 \\
 & 7 & 43 & 97 & 100 & 104 & 90 & 28 & 31 \\
\bottomrule
\end{tabular}
}
\end{table}

\begin{table}[h]
\centering
\caption{\textbf{Base stock, lost-sales regime.} Holdout cost relative to the fixed (median) consumer
(\%, 5-seed means; negative is better; best after rounding in bold). ``Tuned level'' reads the quantile level that is
cheapest on validation.}
\label{tab:bs_lost}
\small
\resizebox{\textwidth}{!}{\begin{tabular}{@{}llrrrrrrrr@{}}
\toprule
Dataset & $L$ & Adaptive & Tuned level & $\tau^\star$-pin. & Blend & ACI & Med.\ direct & Comp.\ DPO & Comp.\ direct \\
\midrule
Energy & 0 & $-40$ & $-41$ & $-40$ & $\mathbf{-43}$ & $\mathbf{-43}$ & $-39$ & $-5$ & $-6$ \\
 & 3 & $+50$ & $+2$ & $+50$ & $+2$ & $+47$ & $+45$ & $\mathbf{-2}$ & $\mathbf{-2}$ \\
 & 7 & $+63$ & $0$ & $+53$ & $0$ & $+62$ & $+50$ & $\mathbf{-5}$ & $\mathbf{-5}$ \\
\addlinespace
Retail & 0 & $-1$ & $-1$ & $-1$ & $-1$ & $\mathbf{-4}$ & $0$ & $-1$ & $0$ \\
 & 3 & $+43$ & $\mathbf{0}$ & $+40$ & $\mathbf{0}$ & $+43$ & $+38$ & $\mathbf{0}$ & $\mathbf{0}$ \\
 & 7 & $+72$ & $\mathbf{0}$ & $+67$ & $\mathbf{0}$ & $+72$ & $+63$ & $\mathbf{0}$ & $\mathbf{0}$ \\
\addlinespace
ETTh1 & 0 & $-38$ & $-60$ & $-40$ & $-59$ & $\mathbf{-68}$ & $-28$ & $-12$ & $-14$ \\
 & 3 & $+57$ & $-6$ & $+51$ & $-4$ & $+8$ & $+81$ & $\mathbf{-13}$ & $\mathbf{-13}$ \\
 & 7 & $+80$ & $\mathbf{0}$ & $+73$ & $\mathbf{0}$ & $+16$ & $+103$ & $+1$ & $+1$ \\
\addlinespace
ETTh2 & 0 & $-52$ & $-51$ & $-49$ & $-48$ & $\mathbf{-66}$ & $-38$ & $-12$ & $-12$ \\
 & 3 & $+10$ & $\mathbf{-4}$ & $+18$ & $-2$ & $+11$ & $+38$ & $0$ & $0$ \\
 & 7 & $+37$ & $\mathbf{0}$ & $+41$ & $\mathbf{0}$ & $+39$ & $+57$ & $+5$ & $+5$ \\
\addlinespace
Electricity & 0 & $-55$ & $-56$ & $-55$ & $-57$ & $\mathbf{-59}$ & $-53$ & $-12$ & $-12$ \\
 & 3 & $+3$ & $\mathbf{-11}$ & $+7$ & $\mathbf{-11}$ & $-2$ & $+11$ & $0$ & $0$ \\
 & 7 & $+32$ & $-1$ & $+33$ & $\mathbf{-2}$ & $+19$ & $+38$ & $0$ & $+2$ \\
\bottomrule
\end{tabular}
}
\end{table}

\section{Model size and architecture}
\label{app:xl}
To see whether the findings depend on the small transformer, we reran the main study and the revision
experiments on Energy and Electricity with two other models, keeping the data, budgets, grid, selection
and seeds unchanged (Point-TPO excluded): a 13.5M-parameter transformer (hidden size 512, 8 heads,
4 layers; 28$\times$ the parameters) and a 0.27M-parameter LSTM (2 layers of width 128, its last hidden
state feeding the same quantile heads). Table~\ref{tab:xl} compares the three.

The consumer-side findings hold for all three. The price of a fixed readout persists (31--48\% of cost),
and $\tstar$-pinball, the blend and ACI recover all of it (98--109\%). The median-targeted fine-tunes
recover all of it with the larger transformer (105--113\%) and on Energy with the LSTM (99--100\%), and
89--91\% on Electricity with the LSTM. The composite fine-tunes fall short with every encoder and trail
$\tstar$-pinball in every seed, by 20--33\% with the larger transformer and by 59--64\% with the LSTM;
capacity narrows the gap that the target creates but does not close it.

The DPO and direct forms stay within 2.2\% of each other in every comparison with both models, in either
direction. Raising $\beta$ to 5 gives about the same mean weight with all three encoders (0.63--0.72),
but costs about 5\% only with the 0.48M transformer; with the larger transformer and with the LSTM the
difference from the direct form is within 1\%. The cost of a stronger brake is therefore specific to
the model, while its weight is not; we do not have an explanation for the difference.

Doubling the pinball budget makes the larger transformer's $\tstar$ readout 7--11\% more expensive and
the LSTM's 4\% more expensive on Energy, so the shared budget does not leave them undertrained there. On
Electricity the doubled budget helps the LSTM (11\% lower $\tstar$ cost, 5/5 seeds), as it helps the
0.48M transformer (7\%); every method shares that budget, and the comparisons above are within a model.

\begin{table}[h]
\centering
\caption{Model size and architecture on Energy and Electricity: the paper's 0.48M-parameter transformer,
a 13.5M-parameter transformer and a 0.27M-parameter LSTM, same budgets, 5 seeds. Price and recoveries
are ratios of 5-seed means, as in Table~\ref{tab:fixed}; DPO $-$ direct is in \% of the direct form's
cost, with the number of seeds where DPO is lower.}
\label{tab:xl}
\small
\resizebox{\textwidth}{!}{\begin{tabular}{@{}lcccccc@{}}
\toprule
 & \multicolumn{3}{c}{Energy} & \multicolumn{3}{c}{Electricity} \\
\cmidrule(lr){2-4}\cmidrule(lr){5-7}
 & Transf. & Transf. & LSTM & Transf. & Transf. & LSTM \\
 & 0.48M & 13.5M & 0.27M & 0.48M & 13.5M & 0.27M \\
\midrule
Price of a fixed readout (\% of cost) & 43 & 31 & 46 & 51 & 48 & 43 \\
\addlinespace\multicolumn{7}{@{}l}{\emph{Share of the price recovered (\%)}} \\
\quad $\tau^\star$-pinball & 100 & 104 & 99 & 99 & 99 & 98 \\
\quad Blend & 100 & 106 & 99 & 100 & 100 & 103 \\
\quad ACI & 100 & 107 & 100 & 101 & 103 & 109 \\
\quad Composite fine-tune, DPO & 40 & 61 & 24 & 40 & 66 & 17 \\
\quad Composite fine-tune, direct & 42 & 58 & 24 & 41 & 63 & 17 \\
\quad Median-targeted fine-tune, DPO & 102 & 111 & 100 & 97 & 106 & 91 \\
\quad Median-targeted fine-tune, direct & 101 & 113 & 99 & 96 & 105 & 89 \\
\addlinespace Composite DPO vs $\tau^\star$-pinball (\%) & +45 & +20 & +64 & +61 & +31 & +59 \\
\addlinespace\multicolumn{7}{@{}l}{\emph{DPO $-$ direct (\% of direct; seeds DPO lower)}} \\
\quad Composite & $+1.1$ (0/5) & $-1.1$ (4/5) & $+0.3$ (2/5) & $+0.7$ (0/5) & $-1.6$ (4/5) & $+0.0$ (2/5) \\
\quad Median-targeted & $-0.1$ (4/5) & $+0.8$ (1/5) & $-0.8$ (5/5) & $-0.6$ (5/5) & $-0.5$ (3/5) & $-1.4$ (4/5) \\
\quad Composite, $2\times$ learning rate & $+0.2$ (3/5) & $-0.8$ (4/5) & $-2.2$ (4/5) & $-0.3$ (3/5) & $-1.1$ (2/5) & $-0.8$ (3/5) \\
\quad Composite, DPO at $\beta=5$ & $+5.3$ (0/5) & $-0.9$ (2/5) & $+0.1$ (3/5) & $+5.0$ (0/5) & $-0.2$ (2/5) & $-0.9$ (2/5) \\
\addlinespace Mean DPO weight $\bar w$, $\beta=2$ / $\beta=5$ & 0.79 / 0.63 & 0.78 / 0.63 & 0.80 / 0.64 & 0.82 / 0.72 & 0.80 / 0.68 & 0.80 / 0.66 \\
\addlinespace\multicolumn{7}{@{}l}{\emph{Pinball at $2\times$ budget vs $1\times$ (\%; seeds lower)}} \\
\quad Fixed readout & $+0.5$ (3/5) & $+0.9$ (2/5) & $-3.8$ (3/5) & $-5.9$ (5/5) & $-4.6$ (4/5) & $-4.5$ (2/5) \\
\quad Read at $\tau^\star$ & $+3.1$ (0/5) & $+11.0$ (0/5) & $+4.0$ (0/5) & $-6.6$ (5/5) & $+7.4$ (0/5) & $-11.3$ (5/5) \\
\bottomrule
\end{tabular}
}
\end{table}

\section{Shift test specified in advance (negative)}
\label{app:h1}
Before the final run we tested whether partially moving a fixed label (the fine-tunes' behaviour on
ETTh1) is a robustness gain under shift or plain shrinkage. Kill criterion, fixed in advance: the
fine-tune must beat ACI, the validation-tuned blend and $\tstar$-pinball on fixed-readout cost on at
least two shifted datasets in at least 4/5 paired seeds, and a per-unit analysis must show that its
advantage does not simply follow the direction of the drift. On Electricity it lost to all three
baselines in 5/5 seeds and won on 2 of 40 series. On ETTh1 it beat $\tstar$-pinball and ACI (step size 0.1) in 5/5 seeds,
by 26\% and 17\%, and beat $\tstar$-pinball on 10 of 11 series. It only tied the blend (lower in 3/5
seeds, by 2\%), and the blend's validation-chosen weight was $\lambda=0$: the plain calibrated median. On both datasets the fine-tune's per-unit advantage
correlated with how low the holdout outcomes ran (Spearman $+0.65$ and $+0.74$), which is the signature
of shrinkage. The hypothesis was rejected.

\section{Sensitivity to the cost ratio}
\label{app:alpha}
\begin{figure}[h]
\centering
\includegraphics[width=\textwidth]{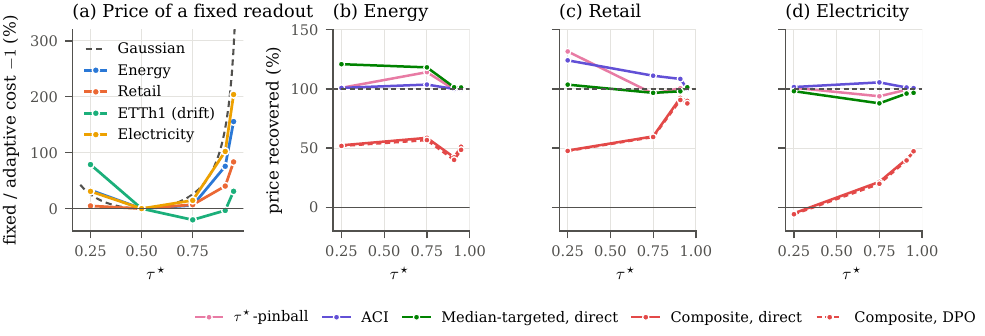}
\caption{(a) Price of a fixed readout for the pinball model against $\tstar$, with the Gaussian value
$\varphi(0)/\varphi(z^\star)-1$ (dashed). (b--d) Share of the price recovered (ratio of 5-seed means);
the dashed line at 100\% is the adaptive consumer. The blend, omitted for legibility, recovers 99--102\%
wherever the price is at least 10\% (Table~\ref{tab:alpha}).}
\label{fig:alpha}
\end{figure}

Every method of Table~\ref{tab:fixed} except Point-TPO and the $2\times$-budget pinball was rerun at
$\alpha\in\{1/3,1,3,10,19\}$ on Energy, Retail, ETTh1 and Electricity with 5 seeds, the validation split, the matched budgets
and, for the multi-quantile fine-tunes, selection over the full $(w_{\mathrm{aux}},\lambda_{\mathrm{cal}})$
grid on validation. The median-targeted fine-tunes use configuration $(0,0)$. Pinball does not depend
on $\alpha$ and is trained once per seed. Table~\ref{tab:alpha} reports the share of the price each
method recovers on the three datasets without strong drift; Table~\ref{tab:alphaett} reports ETTh1,
where the adaptive consumer is not a lower bound and a recovered share is not meaningful.
Figure~\ref{fig:alpha} plots both.

\begin{table}[h]
\centering
\caption{\textbf{Cost-ratio sweep}, holdout. Price: $1-\text{adaptive}/\text{pinball}$ fixed-readout cost (\%).
Recovered share: $(\text{pinball}-\text{method})/(\text{pinball}-\text{adaptive})$, ratio of 5-seed means;
values above 100 beat the adaptive consumer reading pinball. Pred./real.: predicted
(Eq.~(\ref{eq:price})) over realized price on validation. $\alpha=1$ is omitted: the price is zero there
by construction. Rows with a price below 10\% (Energy at $\alpha=3$, Retail at $\alpha\le3$) give unstable
shares.}
\label{tab:alpha}
\small
\resizebox{\textwidth}{!}{\begin{tabular}{@{}llrrrrrrrr@{}}
\toprule
 & & & \multicolumn{6}{c}{Share of the price recovered (\%)} & \\
\cmidrule(lr){4-9}
Dataset & $\alpha$ ($\tstar$) & Price (\%) & $\tau^\star$-pin. & Blend & ACI & Comp.\ DPO & Comp.\ direct & Med.\ direct & Pred./real. \\
\midrule
Energy & 1/3 (0.25) & 25 & 101 & 102 & 101 & 52 & 52 & 121 & 0.73 \\
 & 3 (0.75) & 5 & 114 & 146 & 104 & 57 & 59 & 118 & 1.44 \\
 & 10 (0.91) & 43 & 100 & 100 & 100 & 40 & 42 & 101 & 1.18 \\
 & 19 (0.95) & 61 & 100 & 100 & 100 & 49 & 51 & 101 & 1.14 \\
\addlinespace
Retail & 1/3 (0.25) & 5 & 132 & 131 & 124 & 48 & 48 & 104 & 0.58 \\
 & 3 (0.75) & 7 & 96 & 96 & 111 & 59 & 60 & 97 & 1.28 \\
 & 10 (0.91) & 29 & 101 & 102 & 108 & 91 & 92 & 98 & 1.01 \\
 & 19 (0.95) & 46 & 101 & 99 & 100 & 88 & 90 & 101 & 0.92 \\
\addlinespace
Electricity & 1/3 (0.25) & 24 & 101 & 101 & 102 & -6 & -5 & 98 & 0.98 \\
 & 3 (0.75) & 13 & 94 & 102 & 106 & 20 & 21 & 88 & 1.28 \\
 & 10 (0.91) & 51 & 99 & 100 & 101 & 40 & 41 & 96 & 1.12 \\
 & 19 (0.95) & 67 & 99 & 100 & 101 & 47 & 46 & 97 & 1.09 \\
\bottomrule
\end{tabular}
}
\end{table}

\begin{table}[h]
\centering
\caption{\textbf{Cost-ratio sweep on ETTh1}, holdout: change in fixed-readout cost relative to pinball
(\%, mean of 5 seeds; negative is better). Under drift the adaptive consumer reading a calibrated model
can be worse than the plain median.}
\label{tab:alphaett}
\small
\begin{tabular}{@{}lrrrrrrr@{}}
\toprule
$\alpha$ ($\tstar$) & Adaptive ref. & $\tau^\star$-pin. & Blend & ACI & Comp.\ DPO & Comp.\ direct & Med.\ direct \\
\midrule
1/3 (0.25) & $-44$ & $-45$ & $-45$ & $-45$ & $+11$ & $+11$ & $-42$ \\
1 (0.50) & $+0$ & $+0$ & $-0$ & $-13$ & $+12$ & $+13$ & $+3$ \\
3 (0.75) & $+25$ & $+29$ & $+0$ & $-0$ & $+1$ & $+1$ & $+39$ \\
10 (0.91) & $+3$ & $+2$ & $-22$ & $-26$ & $-24$ & $-23$ & $+10$ \\
19 (0.95) & $-24$ & $-25$ & $-43$ & $-47$ & $-43$ & $-41$ & $-19$ \\
\bottomrule
\end{tabular}

\end{table}

\section{Additional figures}
\label{app:figs}

\begin{figure}[h]
\centering
\includegraphics[width=\textwidth]{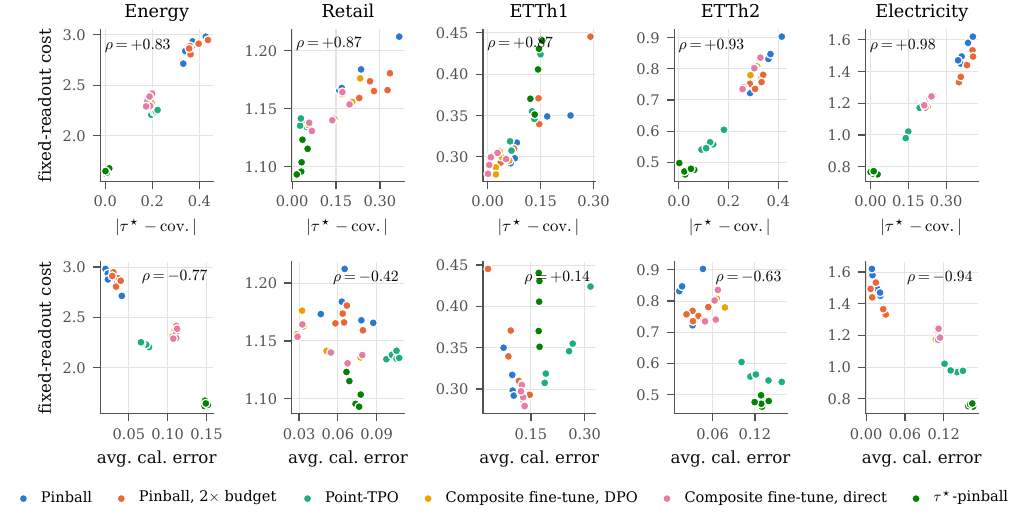}
\caption{Holdout fixed-readout cost of every model and seed (Table~\ref{tab:coverage}) against the
distance of the median's coverage from $\tstar$ (top) and against average calibration error over the
seven levels (bottom). $\rho$: Spearman correlation over all 30 points of a dataset.}
\label{fig:coverage}
\end{figure}

\begin{figure}[h]
\centering
\includegraphics[width=\textwidth]{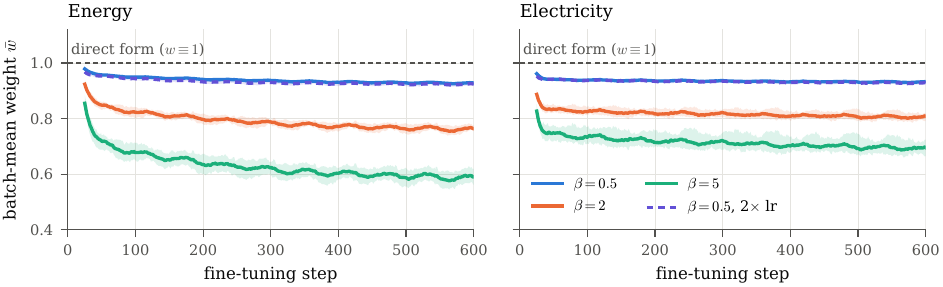}
\caption{Batch-mean DPO gradient weight $\bar w=\mathrm{mean}_i\,2\sigma(-\beta\Delta_i/s)$ during
fine-tuning at configuration $(0,0)$, the one validation selects on both datasets. Lines: mean over
5 seeds of a 25-step moving average; bands: range over seeds. The direct form corresponds to
$w\equiv1$. Doubling the learning rate leaves the weight essentially unchanged.}
\label{fig:dpoweight}
\end{figure}

\end{document}